%% file: paper.tex
\pdfoutput=1
\documentclass[sigconf, nonacm]{acmart}

\AtBeginDocument{%
  }

\usepackage{amsmath,amsfonts}
\usepackage{graphicx}
\usepackage{textcomp}
\usepackage{xcolor}
\usepackage{tikz}
\usepackage{ctable}
\usepackage{multirow}
\usepackage{algorithm}
\usepackage{algpseudocode}
\usepackage{xspace}
\usepackage{bm}
\usepackage{soul}
\usepackage{annotate-equations}
\numberwithin{equation}{section}

\definecolor{color_1}{HTML}{009E73} %
\definecolor{color_2}{HTML}{D55E00} %
\definecolor{color_3}{HTML}{0072B2} %
\definecolor{color_4}{HTML}{000000} %
\definecolor{color_5}{HTML}{E69F00} %
\definecolor{color_6}{HTML}{CC79A7} %
\colorlet{soul_1}{color_1!20}
\colorlet{soul_2}{color_2!20}
\colorlet{soul_3}{color_3!20}
\colorlet{soul_4}{color_4!20}
\colorlet{soul_5}{color_5!20}
\colorlet{soul_6}{color_6!20}
\newcommand{\highlight}[2]{\sethlcolor{#1}\hl{#2}}

\newcommand{\tweakedsim}{\raise.17ex\hbox{$\scriptstyle\mathtt{\sim}$}}
\newcommand{\gtd}{Asterism\xspace}
\newcommand{\insight}[1]{\par\vspace{0.06in}\noindent\fcolorbox{black!60}{black!6}{\parbox{\dimexpr\columnwidth-2\fboxsep-2\fboxrule\relax}{\textbf{Insight.} \emph{#1}}}\par\vspace{0.06in}}

\begin{document}

\title{\gtd: 3D Parallel Sparse Attention for Large-Scale Graph Transformers}

\author{Cunyang Wei}
\email{cunyang@umd.edu}
\orcid{0009-0001-8910-4951}
\affiliation{%
  \institution{Department of Computer Science\\University of Maryland}
  \city{College Park}
  \state{Maryland}
  \country{USA}
}

\author{Abhinav Bhatele}
\email{bhatele@cs.umd.edu}
\orcid{0000-0003-3069-3701}
\affiliation{%
  \institution{Department of Computer Science\\University of Maryland}
  \city{College Park}
  \state{Maryland}
  \country{USA}
}

\renewcommand{\shortauthors}{C.~Wei and A.~Bhatele}

\begin{abstract}
\input{abstract}
\end{abstract}

\maketitle

\section{Introduction}
\label{sec:intro}
\input{intro}

\section{Background and Challenges}
\label{sec:bg}
\input{bg}

\section{\gtd: Multi-dimensional Parallel GT}
\label{sec:design}
\input{design}

\section{A Fused Sparse Multi-head Attention Kernel}
\label{sec:kernel}
\input{kernel}

\section{Performance and Memory Model}
\label{sec:model}
\input{model}

\section{Experimental Setup}
\label{sec:setup}
\input{setup}

\section{Results}
\label{sec:results}
\input{results}

\section{Conclusion}
\label{sec:conc}
\input{conc}

\section*{Acknowledgment}
\input{ack}

\bibliographystyle{ACM-Reference-Format}
\bibliography{../bib/cite,../bib/pssg}

\end{document}

%% file: abstract.tex
Graph transformers (GTs) have emerged as a promising graph neural network
approach to learn from graph data. GTs allow nodes to attend directly to
other nodes, and have improved the state of the art in various areas of
science from weather forecasting to molecular and materials modeling.
However, full-graph GT training on graphs with millions of nodes
exceeds the memory capacity and practical runtime limits of a single GPU.
Existing distributed GT systems rely on suboptimal parallel strategies and
kernels, and they fail to scale to large GPU counts. We present \gtd, a new
library for training GTs, which tackles these challenges and scales to graphs
with billions of edges and millions of nodes, on over a thousand GPUs.
We employ a custom 3D hybrid parallel approach in \gtd to parallelize
training. To improve computational efficiency, we develop fused graph
attention kernels for graphs that are highly sparse and have highly uneven
node degrees. Furthermore, we introduce a performance model to predict the
best strategy and configuration at any scale.
We evaluate \gtd on Perlmutter, where it runs up to 3.7$\times$ faster
than the parallel strategies of prior work.  Our strong scaling results
further demonstrate its parallel efficiency.

%% file: intro.tex
Much real-world data can be represented as graphs,
such as social networks~\cite{GNN-social-recommendation},
citation and product networks~\cite{ogb},
molecules~\cite{gilmer2017mpnn}, and knowledge graphs~\cite{schlichtkrull2018rgcn}.
Graph neural networks or GNNs~\cite{GNN-model} have
shown high accuracy on many tasks~\cite{KipfW16, GAT, graphsage}.
However, classic GNNs based on message passing (MPNNs)
can suffer from over-smoothing~\cite{deeper-insights-gnn}, over-squashing~\cite{alon2021bottleneck},
and a weak ability to learn long-range dependencies~\cite{dwivedi2022lrgb}.

Transformers have demonstrated their strength in many domains, including
language~\cite{vaswani2017attention} and video~\cite{arnab2021vivit}. In graph
learning, graph transformers (GTs) are an effective approach that allows a
node to attend directly to other nodes, and thereby to gain
stronger long-range modeling ability and expressiveness~\cite{ying2021graphormer, kreuzer2021san, rampasek2022gps}.
GT-based networks have shown unprecedented capabilities in domains such as climate
science~\cite{price2025gencast}, molecular and materials
modeling~\cite{liao2023equiformer}, and graph foundation models~\cite{graphbff2026}.

Many real-world graphs are extremely large, with more than a million
nodes and billions of edges. The computation and memory complexity of a dense GT are
both $O(N^2)$ in the number of nodes $N$, therefore running a dense GT on these
graphs is prohibitive. Sparse GTs reduce this cost to $O(E)$ by restricting
attention to the edges of the graph. Recent works show that sparse GTs
can reach ML accuracy comparable to that of dense
GTs~\cite{shirzad2023exphormer, shirzad2024spexphormer, deng2024polynormer,
shi2021unimp, graphbff2026}. Hence, sparse GTs have become a common choice
for large-scale graph learning tasks. However, the memory and the
training time on very large datasets are still expensive.
This motivates the development of distributed training frameworks for sparse GTs.

Computing the attention of sparse GTs efficiently on a GPU is challenging.
1) The adjacency matrix of a real-world graph is usually sparse,
i.e., it has very few non-zeros. This makes the attention in sparse GTs extremely
sparse and thus memory bound. A fused kernel is important to reduce the memory
traffic~\cite{dao2022flashattention, dao2024flashattention2, li2025fused3s}.
2) Real-world graphs are skewed, i.e., a few nodes have far more neighbors
than the others. The attention work thus differs
by orders of magnitude from one node to another. The attention kernel
therefore has to take load balance into account.

When we distribute the training across multiple GPUs, the following challenges arise.
1) Sparse graph attention involves a sampled dense-dense matrix
multiplication (SDDMM)~\cite{bharadwaj2022distributed}, which is harder
to parallelize than a regular matrix multiplication. This is because parallel GTs have to
jointly partition the feature matrices and the sparse attention matrix.
2) The number of nodes $N$ is very large.
The commonly used 1D partition can neither relieve the memory pressure nor
scale efficiently to many GPUs. A framework must therefore
decompose the GT along multiple dimensions.

Existing distributed GT frameworks do not address these challenges.
They either rely on attention-head parallelism~\cite{zhang2024torchgt, lin2026dac},
which cannot scale beyond the number of heads, or on all-gather-based 1D
parallelism~\cite{lin2026dac}, which stops scaling on a very large number of GPUs.
Moreover, none of them optimizes the sparse attention kernel.
These gaps motivate us to build a framework that shards the tensors and
graph along multiple dimensions to scale to a large number of GPUs, and that
optimizes both computation and communication according to the graph
structure.

In this paper, we present \gtd, which supports several popular GT variants,
namely Exphormer~\cite{shirzad2023exphormer}, UniMP~\cite{shi2021unimp}, and GraphTransformer~\cite{dwivedi2020gt}.
Our key idea is to arrange the GPUs along three dimensions, which lets us decompose the
graph attention computation over the rows and the columns of the attention matrix
and over the attention heads. We develop a combined
memory, computation, and communication model that selects the best parallel
configuration for the given hardware and dataset.
To further improve the efficiency, we fuse SDDMM, online softmax,
and SpMM into a single GPU kernel and optimize it for highly sparse and skewed graphs.
We evaluate \gtd on the Perlmutter supercomputer, where \gtd substantially outperforms
prior distributed GT frameworks.

Our key contributions are summarized as follows:
\begin{itemize}
\item We present \gtd, a hybrid parallel training system for sparse graph
transformers that supports several common GT models. To the best of
our knowledge, it is the first framework to scale GT training to
over a thousand GPUs.
\item We design 2D graph attention and combine it
with head parallelism into a hybrid 3D parallel scheme.
We further develop sparsity-aware communication and communication-computation
overlap on top of the hybrid parallel scheme.
\item We develop a fused SDDMM, online softmax, and SpMM kernel and carefully
optimize it to handle highly sparse and skewed graphs. Compared with the
baselines, our kernel greatly improves the computation efficiency.
\item We propose a performance and memory model that automatically
predicts the best parallel configuration for a given GPU count and dataset.
\item We evaluate \gtd on
Perlmutter and achieve up to 3.7$\times$ speedup over the parallel
strategies of prior work. We also show strong scaling up to 1,024 GPUs,
the largest-scale graph transformer training reported to date.
\end{itemize}

%% file: bg.tex
In this section, we provide an overview of sparse GTs,
examine existing distributed GNN and GT systems, and LLM
attention optimizations. Finally, we derive the design insights of \gtd.

\subsection{Sparse Graph Transformers}
\label{sec:bg-attn}

\begin{figure}[h]
  \centering
  \includegraphics[width=\linewidth]{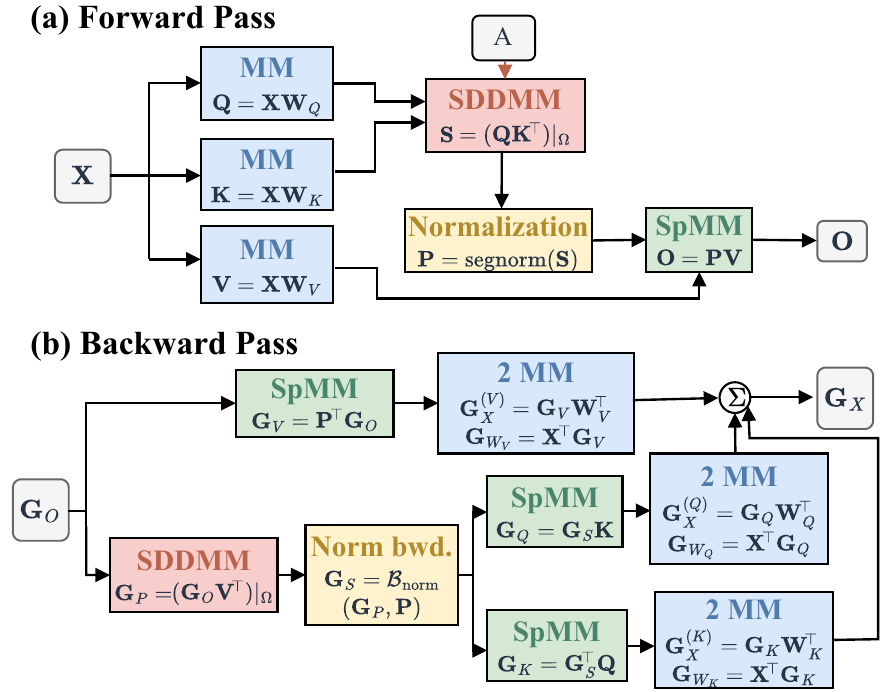}
  \caption{The computational graph of sparse graph attention: (a) forward
  pass; (b) backward pass.}
  \label{fig:gt}
\end{figure}

We first describe one layer of a sparse GT. For each of its $H$ heads,
the layer projects the $d$-dimensional features
$\mathbf{X} \in \mathbb{R}^{N \times d}$ of the $N$ nodes to queries, keys,
and values
\begin{equation}
\mathbf{Q}_h = \mathbf{X}\mathbf{W}_{Q,h}, \quad \mathbf{K}_h = \mathbf{X}\mathbf{W}_{K,h}, \quad \mathbf{V}_h = \mathbf{X}\mathbf{W}_{V,h}
\end{equation}
of width $d_h = d/H$. A sparse GT
restricts attention to a mask $\mathbf{A} \in \{0,1\}^{N \times N}$ with $E$
non-zeros, the sparse attention matrix: node $i$ attends to node $j$ only if
$A_{ij} = 1$. As shown in
Figure~\ref{fig:gt}, the forward pass of the attention for one head consists of three steps:

\vspace{0.08in}
\noindent\textbf{(1)~Scoring (SDDMM)}: a score is computed only for the
non-zeros of the mask, which is a sampled dense-dense matrix multiplication:
\begin{equation}
\mathbf{S}_h = \left( \mathbf{Q}_h \mathbf{K}_h^\top \right) \odot \mathbf{A}, \qquad s_{ij} = \phi\left(\mathbf{q}_i, \mathbf{k}_j, t_{ij}\right)
\end{equation}
where $s_{ij}$ is the score of nodes $i$ and $j$, $\phi$ is a scaled dot
product, and $t_{ij}$ is the type of edge $(i, j)$.

\vspace{0.08in}
\noindent\textbf{(2)~Normalization}: every row of $\mathbf{S}_h$ is normalized
over its non-zeros, which gives the attention weights $\mathbf{P}_h$.

\vspace{0.08in}
\noindent\textbf{(3)~Aggregation (SpMM)}: the normalized scores weight the
values of the neighbors, which is a sparse-dense matrix multiplication:
\begin{equation}
\mathbf{O}_h = \mathbf{P}_h \mathbf{V}_h
\end{equation}

\vspace{0.08in}
The backward pass consists of three SpMMs
($\partial\mathbf{V} = \mathbf{P}^\top \partial\mathbf{O}$,
$\partial\mathbf{Q} = \partial\mathbf{S}\,\mathbf{K}$,
$\partial\mathbf{K} = \partial\mathbf{S}^\top \mathbf{Q}$) and one SDDMM
($\partial\mathbf{P} = (\partial\mathbf{O}\,\mathbf{V}^\top) \odot \mathbf{A}$),
with the backward of the normalization in between.

Mainstream GTs compute the attention with the steps above and differ
in the mask, the score $\phi$, and the normalization.
Table~\ref{tab:models} lists three common GT models.
UniMP~\cite{shi2021unimp} attends over the graph edges with a dot product and a
softmax. GraphTransformer~\cite{dwivedi2020gt} replaces the softmax with a
clamped exponential, and Exphormer~\cite{shirzad2023exphormer} further adds
expander edges and virtual nodes to the mask and gates the score by edge type.
We build the kernels and the parallelization for the shared attention step, so \gtd
supports all three models.

\begin{table}[h]
  \caption{Three popular GT models.}
  \label{tab:models}
  \centering
  \resizebox{\columnwidth}{!}{
  \begin{tabular}{lllll}
    \toprule
    Model & Augmented edges & Global tokens & Score $\phi$ & Normalization \\
    \midrule
    Exphormer~\cite{shirzad2023exphormer} & expander & virtual nodes & $(\mathbf{q} \odot \mathbf{g}_t)\cdot\mathbf{k}$ & clamped exp. \\
    UniMP~\cite{shi2021unimp} & -- & -- & $\mathbf{q}\cdot\mathbf{k}$ & softmax \\
    GraphTransformer~\cite{dwivedi2020gt} & -- & -- & $\mathbf{q}\cdot\mathbf{k}$ & clamped exp. \\
    \bottomrule
  \end{tabular}
  }
\end{table}

\subsection{Distributed GNN and GT Training}
\label{sec:bg-dist}
\label{sec:motiv-limits}

A GNN layer aggregates the features of the neighbors with fixed edge weights,
which is a single SpMM. Many works study how to parallelize GNN training on
CPU and GPU clusters~\cite{roc-gnn, md2021distgnn, dgcl, sancus,
zhuang2025supergcn}. In particular, CAGNET~\cite{cagnet} parallelizes this
SpMM with 1D to 3D algorithms, and
Plexus~\cite{ranjan:sc2025} scales a 3D algorithm to 2,048 GPUs.
\textbf{However, attention breaks the SpMM recipe in three ways.}
First, every layer recomputes the edge weights from the queries and keys at
both ends of an edge. A block of the attention matrix therefore needs the features of its
rows as well as of its columns, whereas an SpMM needs only the column side.
Bharadwaj et al.~\cite{bharadwaj2022distributed} handle this case on CPU
clusters with sparsity-agnostic 1.5D and 2.5D algorithms for the SDDMM--SpMM
sequence of a GAT forward pass, which inspired our work.
Second, each row is normalized over all of its non-zeros. The partial results
of a split row simply add up in an SpMM, but they cannot be normalized before
all of them are known. Third, an SpMM can split the feature dimension freely,
but an attention score sums over all features of a head before the
exponential, so splitting them would require reducing a partial score on
every edge.

Other frameworks~\cite{bns-gcn, pipegcn, mostafa2022sar} partition the graph to minimize the edge cut and
exchange only the features of boundary nodes. The communication and memory of
these schemes grow with the number of boundary nodes, so they rely on a good
partition. However, recent sparse GTs such as Exphormer~\cite{shirzad2023exphormer}
add expander edges and virtual nodes to capture long-range interactions, and
both work against a partitioner.
Expander edges join random pairs of nodes, and a virtual node joins all nodes,
so many edges cross partitions no matter how the graph is split.

Among distributed GT frameworks, TorchGT~\cite{zhang2024torchgt} uses
Ulysses-style head parallelism~\cite{jacobs2023ulysses} and reorders the graph
by METIS~\cite{metis}. It also randomly replaces the edges of sparse clusters
with dense blocks, which changes the graph structure.
Lin et al.~\cite{lin2026dac} offer two strategies. GP-AG partitions the rows
and all-gathers the full keys and values, while GP-A2A uses head parallelism.
They also build a selector to pick one of the two based on a time model.
\textbf{Both strategies fail to scale on large graphs.} Head parallelism cannot
use more GPUs than heads, and every GPU stores and traverses the whole edge
list. GP-AG shrinks the computation as GPUs are added, but every GPU still
receives and stores the keys and values of all $N$ nodes. Moreover, neither strategy
exploits the sparsity, although a GPU needs only the non-zeros of its block.

\insight{Training GTs on large graphs needs a parallel method that reduces both
the training time and the memory usage as GPUs are added and that
exploits the sparsity of the graph.}

\subsection{Attention Optimizations}
\label{sec:bg-llm}
\label{sec:motiv-llm}

Mathematically, sparse GTs and sparse attention in LLMs solve a similar
problem. DeepSeek Sparse Attention~\cite{deepseek2025v32}
selects the top-$k$ keys of every query to make it sparse.
FlashAttention~\cite{dao2022flashattention, dao2024flashattention2} fuses the
scoring, softmax, and aggregation into one kernel,
so the score matrix never goes to GPU
memory. The backward pass recomputes the scores instead of reading them back.
Since attention is memory bound, the extra computation costs little, and the
saved memory traffic makes attention faster.

Other LLM methods target long sequences.
Flash-decoding~\cite{dao2023flashdecoding} splits the keys of a
long row into chunks, computes a partial result for each chunk, and then merges
the partials. Ring Attention~\cite{liu2023ring} rotates key and value blocks
around a ring of GPUs, so each GPU holds only $O(N/G)$ of the sequence and the
transfers overlap with the computation.
Mesh-Attention~\cite{chen2025mesh} generalizes the ring. It assigns every GPU
a two-dimensional tile of the query-key matrix instead of a single row, which
lowers the communication volume of dense attention.
DeepSpeed-Ulysses~\cite{jacobs2023ulysses}
switches from a sequence partition to a head partition with an all-to-all
before the attention and switches back after it. Megatron sequence
parallelism~\cite{korthikanti2023sp} shards the activations along the sequence
and replaces each all-reduce with a reduce-scatter and an all-gather.

\vspace{0.08in}
\noindent\textbf{Why LLM attention parallelism does not transfer directly.}
Three properties of graphs set GT training apart.
\emph{(1)~The sparsity pattern is static.}  Unlike LLM sparse attention, which
selects the top-$k$ keys of each query~\cite{deepseek2025v32}, a GT attends
over the graph, which is known before training and shared by all layers and
heads. The attention matrix can thus be partitioned once, and its blocks and
communication plans stay fixed for the whole run.
\emph{(2)~The sequence is much longer.} Graph datasets contain
$10^6$--$10^8$ nodes (tokens), far more than an LLM training sequence.
Some LLM methods may therefore still fail to fit the graph and its Q, K, and V
in GPU memory, while others reach only
suboptimal parallel efficiency~\cite{jacobs2023ulysses, liu2023ring}.
\emph{(3)~The degree distribution is skewed.} Top-$k$ selection gives every
query the same number of keys~\cite{deepseek2025v32}.
Many real-world graphs, in contrast, have right-skewed,
heavy-tailed degree distributions~\cite{mitzenmacher2004brief, broido2019scale}.
GTs therefore need to consider load balance optimizations.

\insight{1)~A fused attention kernel is necessary for GTs, whose sparse
attention is even more memory bound than that in LLMs.
2)~A GT framework has to adapt LLM attention optimizations to address static
sparsity, long sequences, and highly skewed graphs.}

%% file: design.tex
\gtd uses the common GT structure as described in Section~\ref{sec:bg-attn}.
In this section, we describe the new methods that we propose to parallelize it to scale to a large number of GPUs.

\begin{figure*}[t]
  \centering
  \includegraphics[width=\textwidth]{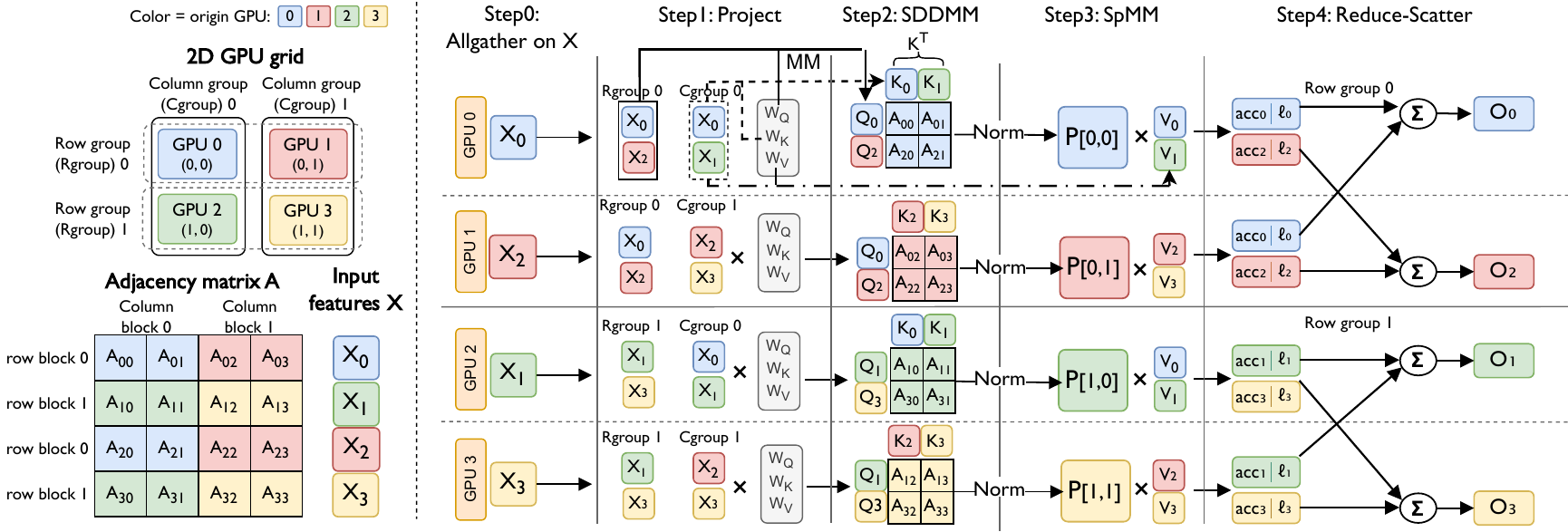}
  \caption{2D graph attention on a $2 \times 2$ grid of four GPUs. The left
  side shows the GPU grid and the partition of the adjacency matrix
  $\mathbf{A}$ and the input features $\mathbf{X}$, where the color marks the
  GPU that stores a cell or a chunk. The right side shows the forward pass of
  one layer on every GPU. Subscripts denote chunks, and $\mathbf{P}[r,c]$
  denotes the exponentiated scores of block $\mathbf{A}[r,c]$.}
  \label{fig:overview}
\end{figure*}

\subsection{2D Graph Transformer}
\label{sec:fused2d}
\label{sec:layout}

To reduce the computation and memory usage, we partition the attention operation
along two dimensions. Figure~\ref{fig:overview} shows an example
on four GPUs. Below, we describe how we partition the tensors across the
GPUs and the forward pass of one layer.

Given $G$ GPUs, we arrange them into a virtual grid with $G_r$ rows and
$G_c$ columns, so that $G = G_r \times G_c$.
Figure~\ref{fig:overview} (top left) shows a $2 \times 2$ grid of four GPUs.
GPU $(r, c)$ sits in row $r$ and column $c$ of the grid and has rank
$r G_c + c$. The $G_c$ GPUs that share a row of the grid form a \emph{row
group}, and the $G_r$ GPUs that share a column form a \emph{column group}.
GPU 1, for example, sits at $(0, 1)$. It shares row group 0
with GPU 0 and column group 1 with GPU 3.

Next, we describe how we partition the adjacency matrix $\mathbf{A}$ and the
feature matrix $\mathbf{X}$ over this grid. As shown
in Figure~\ref{fig:overview} (bottom left), we split the graph nodes into $G$
chunks of $|N|/G$ nodes, which cuts $\mathbf{A}$ into $G \times G$ cells.
We then group the rows of $\mathbf{A}$ into $G_r$ row blocks and its columns
into $G_c$ column blocks. The chunks in a column block are consecutive,
whereas the chunks in a row block are interleaved.
GPU $(r, c)$ stores block $\mathbf{A}[r,c]$, the part of the matrix where row
block $r$ meets column block $c$. We split $\mathbf{X}$ into the same $G$ chunks.
GPU $(r, c)$ is responsible for chunk $k = c G_r + r$ and stores $\mathbf{X}_k$.
The color of a cell in Figure~\ref{fig:overview} (bottom left)
marks the GPU that stores it. For example, GPU 1 stores
block $\mathbf{A}[0,1]$, which contains the four red cells
$\mathbf{A}_{02}$, $\mathbf{A}_{03}$, $\mathbf{A}_{22}$, and
$\mathbf{A}_{23}$, where row block 0 meets column block 1.
It also stores chunk $\mathbf{X}_2$.

\begin{algorithm}[h]
  \caption{Forward pass of 2D graph attention on GPU $(r, c)$.}
  \label{alg:fused2d}
  \begin{algorithmic}[1]
  \Function{Forward}{$\mathbf{X}_k, \mathbf{A}[r,c], \mathbf{W}$}
  \sethlcolor{soul_1}
  \State // Step 0: all-gather on $\mathbf{X}$
  \State \hl{\textbf{All-gather} $\mathbf{X}_{row}$ ($|N|/G_r$ rows) across \textbf{row} group}
  \State \hl{\textbf{All-gather} $\mathbf{X}_{col}$ ($|N|/G_c$ rows) across \textbf{column} group}
  \sethlcolor{soul_2}
  \State // Step 1: project
  \State \hl{$\mathbf{Q} = \mathbf{X}_{row}\mathbf{W}_Q$; \ $\mathbf{K}, \mathbf{V} = \mathbf{X}_{col}\mathbf{W}_K, \mathbf{X}_{col}\mathbf{W}_V$}
  \sethlcolor{soul_3}
  \State // Step 2: SDDMM and normalization
  \State \hl{$\mathbf{S} = (\mathbf{Q}\mathbf{K}^\top) \odot \mathbf{A}[r,c]$; \ $\mathbf{P}[r,c] = \exp(\mathbf{S})$}
  \sethlcolor{soul_4}
  \State // Step 3: SpMM
  \State \hl{$\mathbf{acc} = \mathbf{P}[r,c]\,\mathbf{V}$; \ $\mathbf{l} = \mathbf{P}[r,c]\,\mathbf{1}$}
  \sethlcolor{soul_5}
  \State // Step 4: reduce-scatter
  \State \hl{\textbf{Reduce-scatter} $[\mathbf{acc} \,|\, \mathbf{l}]$ across \textbf{row} group}
  \State \hl{$\mathbf{O}_k = \mathbf{acc} / (\mathbf{l} + \epsilon)$}
  \State \textbf{Return} $\mathrm{Norm}(\mathbf{X}_k + \mathbf{O}_k\mathbf{W}_O)$
  \EndFunction
  \end{algorithmic}
\end{algorithm}

Algorithm~\ref{alg:fused2d} shows the forward pass of one layer on GPU
$(r, c)$, and the right side of Figure~\ref{fig:overview} shows the same
steps on all four GPUs. We take GPU 0 as an example.
In step 0 (\highlight{soul_1}{lines 3--4}), the GPU all-gathers $\mathbf{X}_{row}$
across its row group and $\mathbf{X}_{col}$ across its column group. As in
Figure~\ref{fig:overview}, GPU 0 receives $\mathbf{X}_2$ from GPU 1 in row
group 0 and $\mathbf{X}_1$ from GPU 2 in column group 0.
In step 1 (\highlight{soul_2}{line 6}), the GPU projects the gathered
features. Every GPU keeps a full copy of the weights ($\mathbf{W}_Q$, $\mathbf{W}_K$,
and $\mathbf{W}_V$), which take $O(d^2)$ memory. Since $d$ is only 64
to 256 in GTs, this memory overhead is negligible.
A non-zero in row $i$ and column $j$ means that node $i$
attends to node $j$, so the GPU computes the queries from $\mathbf{X}_{row}$
and the keys and values from $\mathbf{X}_{col}$. GPU 0 thus gets
$\mathbf{Q}_0$, $\mathbf{Q}_2$, $\mathbf{K}_0$, $\mathbf{K}_1$,
$\mathbf{V}_0$, and $\mathbf{V}_1$.

Step 2 (\highlight{soul_3}{line 8}) is the SDDMM. It computes a score for
every non-zero of the block and exponentiates it, which gives
$\mathbf{P}[r,c]$ with entries $p_{ij}$. Step 3
(\highlight{soul_4}{line 10}) is the SpMM. For every row $i$, it computes the
\emph{unnormalized} weighted sum
$\mathbf{acc}_i = \sum_{j} p_{ij}\mathbf{v}_j$ and the normalizer
$l_i = \sum_j p_{ij}$ over the neighbors $j$ in column block $c$.
Note that steps 2 and 3 need no communication, since the GPU already holds all the
inputs of its block. We can therefore fuse the SDDMM, normalization, and
SpMM into one kernel (Section~\ref{sec:kernel}).

The $\mathbf{acc}_i$ and $l_i$ from step 3 are only \emph{partial} results of
row $i$, since each GPU holds only one column block. The remaining partials
are on the other GPUs of the row group. In step 4
(\highlight{soul_5}{lines 12--13}), we therefore follow
flash-decoding~\cite{dao2023flashdecoding} and merge the partials with a
reduce-scatter of $[\mathbf{acc} \,|\, \mathbf{l}]$ across the row group,
which adds up the partials of each row and sends the sum to the GPU
responsible for the row. This GPU then divides $\mathbf{acc}$ by
$\mathbf{l}$. In Figure~\ref{fig:overview}, GPUs 0 and 1 each hold a partial
of chunks 0 and 2, so GPU 0 obtains $\mathbf{O}_0$ and GPU 1 obtains
$\mathbf{O}_2$. For softmax, the kernel also returns the row maximum, and the
merge rescales the partials before adding them.

The backward pass mirrors the forward pass. Each GPU all-gathers the gradients
of the partials across its row group, and the kernel computes the gradients of
the block. A reduce-scatter across the column group
and another across the row group then return the gradient of $\mathbf{X}$ to
the GPUs. At the end, the GPUs all-reduce the gradients of the
weights.

\vspace{0.08in}
\noindent\textbf{Gathering $\mathbf{X}$ or $\mathbf{K}\mathbf{V}$.}
Algorithm~\ref{alg:fused2d} gathers the input $\mathbf{X}$ and projects it
locally, which we call the $\mathbf{X}$ form. The GPUs of a column
group project the same rows. In
Figure~\ref{fig:overview}, GPUs 0 and 2 both compute $\mathbf{K}_0$,
$\mathbf{K}_1$, $\mathbf{V}_0$, and $\mathbf{V}_1$. Alternatively, each GPU
can project its chunk of $|N|/G$ rows first and then gather $\mathbf{K}$ and
$\mathbf{V}$ across the column group and $\mathbf{Q}$ across the row group.
This $\mathbf{K}\mathbf{V}$ form projects every row only once, but its column
gather moves two tensors. The two ways of gathering are
a tradeoff between communication and computation. The $\mathbf{X}$ form is
faster when the gather moves much data, and the $\mathbf{K}\mathbf{V}$
form is faster when the projections are expensive, as in wide models, or when
the gathered chunks are small (Section~\ref{sec:model-comm}).
\gtd follows a strategy similar to that of
Section~\ref{sec:model} to predict the time and the memory of both forms and
selects the best one at runtime.

\vspace{0.08in}
\noindent\textbf{1D graph attention.} Our 2D graph attention reduces to 1D graph
attention when its grid has a single column block ($G_c = 1$). The column group
then spans all $G$ GPUs and the row group shrinks to one GPU. Each GPU
gathers all $|N|$ nodes across the $G$ GPUs, in either the $\mathbf{X}$ form or
the $\mathbf{K}\mathbf{V}$ form. It then holds complete rows of $\mathbf{A}$
and computes their attention locally. The $\mathbf{K}\mathbf{V}$ form
of the grid $(G, 1, 1)$ is the GP-AG strategy of Lin et
al.~\cite{lin2026dac}.
The head axis (Section~\ref{sec:head}) also applies to this grid and
gives the 1D + head grid $(G_r, 1, G_h)$, similar to hybrid sequence
parallelism in LLM training~\cite{fang2024usp, gu2024loongtrain}.
So does sparsity-aware communication (Section~\ref{sec:sparsecomm}).

\subsubsection{Memory-scalable Variant}
\label{sec:streamed}

2D graph attention keeps the whole column block for the backward pass. The
gathered $\mathbf{X}_{col}$, $\mathbf{K}$, and $\mathbf{V}$ each have $|N|/G_c$
rows, so a GPU needs $O(|N|/G_c + |N|/G_r)$ memory, which can exceed its capacity
on large graphs.
To address this problem, we introduce \emph{streamed} 2D attention. It
splits the column block into $n_{sub}$ sub-blocks and processes them one by
one. A GPU thus keeps only one sub-block in memory at a time and accumulates
the partial results across the sub-blocks. Similar to
FlashAttention~\cite{dao2022flashattention}, the backward pass recomputes
each sub-block instead of saving it. The memory per GPU drops to
$O(|N|/G_r + |N|/(G_c n_{sub}))$.

This strategy costs extra time, since the backward pass repeats the gathers and
the projections. \gtd therefore uses the streamed attention only when
the memory model of Section~\ref{sec:model-mem} predicts that a configuration
does not fit in GPU memory without it.

\subsection{Adding Head Parallelism to \gtd}
\label{sec:head}

The 2D grid partitions the graph nodes. The heads of an attention layer offer one
more axis. In \gtd, we add the heads as a \textbf{third dimension}
of the grid, which is known as head parallelism~\cite{jacobs2023ulysses}.
This dimension has $G_h$ GPUs, so that $G = G_r \times G_c \times G_h$. The
$G_h$ GPUs that share a block form a \emph{head group}, and each of them
computes the block for $H/G_h$ of the heads.

\begin{figure}[h]
  \centering
  \includegraphics[width=0.8\linewidth]{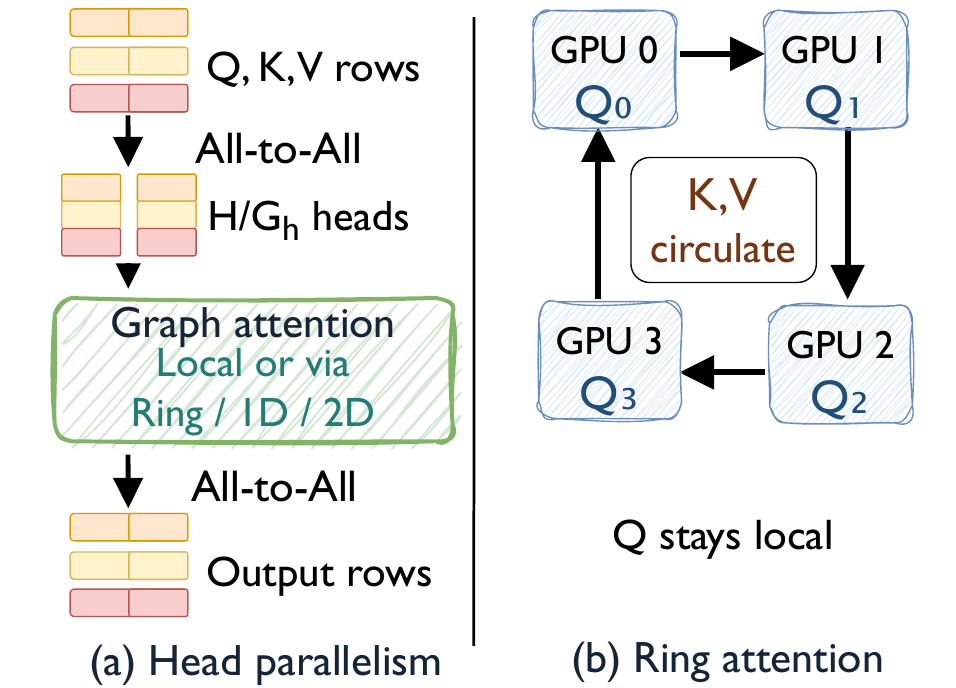}
  \caption{Head parallelism (a), and ring
  attention (b).}
  \label{fig:1d}
\end{figure}

Figure~\ref{fig:1d}(a) shows how the head axis works. An all-to-all
inside the head group first exchanges the $\mathbf{Q}$, $\mathbf{K}$, and
$\mathbf{V}$ rows of each GPU for heads, so that a GPU holds the
$|N|/(G_r G_c)$ rows of its head group for $H/G_h$ heads. The graph
attention then runs on these head slices,
and a second all-to-all returns the output from heads to rows.
The head axis shrinks the gathers and the
reduce-scatter, since every row that they move is only $d/G_h$ wide, but it
adds two all-to-alls inside the head group. We place the head axis on the
innermost ranks, where GPU $(r, c, h)$ has rank $(r G_c + c) G_h + h$. This
placement lets the all-to-alls run over the fast NVLink interconnect whenever
possible. Section~\ref{sec:model} analyzes these costs in detail.

The grid $(1, 1, G)$ uses the head axis alone. It is the GP-A2A strategy of
Lin et al.~\cite{lin2026dac}, and Section~\ref{sec:res-time} shows its
limitations compared with our hybrid parallel scheme.

\subsection{Communication Optimizations}
\label{sec:opt}

Next, we introduce two optimizations to further reduce communication time.

\vspace{0.08in}
\noindent\textbf{Sparsity-aware communication.}\label{sec:sparsecomm}
We observe that each GPU needs only the rows of $\mathbf{X}$ that correspond
to the non-zeros of its block of the adjacency matrix $\mathbf{A}$.
In the column gather of the 2D layer, GPU $(r,c)$ needs only the non-empty
columns of this block. In the row gather and the partials
reduce-scatter, it needs only the non-empty rows.
Because the graph is static, this sparsity pattern is known before
training. We can therefore use sparsity-aware communication to reduce the
communication cost~\cite{cagnet-sparsity-aware, zhuang2026shiro}.
\gtd replaces a dense all-gather with an all-to-all-v over static index sets.
Each sender compresses the rows its
receivers need, and each receiver gets exactly its rows in block-local order.

\vspace{0.08in}
\noindent\textbf{Communication and computation overlap.}\label{sec:overlap}
To further reduce the communication overhead, we overlap communication with
computation. In the backward pass of 2D graph attention, a reduce-scatter
across the column group returns the gradients of the column block to the GPUs
that are responsible for its chunks. It starts only after the kernel has
computed the gradients of the
whole block. However, the kernel computes the gradients of different columns
independently. We therefore split the column block into $n_{sub}$ sub-blocks.
Unlike the streamed attention (Section~\ref{sec:streamed}), this split affects
only the backward pass and recomputes nothing.
When the kernel finishes sub-block $u$, the process issues the reduce-scatter of
its gradients asynchronously and starts the kernel on sub-block $u+1$. The
communication of one sub-block thus overlaps with the computation of the
next. In addition, as shown in Figure~\ref{fig:gt},
$\partial\mathbf{Q}$ does not depend on $\partial\mathbf{K}$ and
$\partial\mathbf{V}$. We therefore overlap the computation of
$\partial\mathbf{Q}$ with the reduce-scatter of the last sub-block.
The streamed attention overlaps its gathers in the same way. It issues the
gather of sub-block $u+1$ before the kernel of sub-block $u$ starts.

\subsection{Implementing Existing Methods in \gtd}
\label{sec:ring}

\gtd also supports ring
attention~\cite{liu2023ring}, which needs the least memory of all strategies
(Figure~\ref{fig:1d}(b)). Instead of gathering all nodes, the GPUs rotate
their chunks around a ring with point-to-point transfers.
At hop $u$, GPU $r$ holds chunk $c = (r - u) \bmod G$. It runs the kernel on
the sub-block $\mathbf{A}_{r,c}$ while the chunk travels on to the next GPU of
the ring, so the transfers overlap with the kernels. After $G$ hops, the
partials of the $G$ sub-blocks add up to complete rows.
A GPU thus never holds more than one chunk of $|N|/G$ rows. In dense attention,
the computation of a hop hides the cost of its P2P transfer. Graph
attention, however, is extremely sparse, which makes ring attention expensive.
Nevertheless, the ring attention is still the most memory-efficient parallel scheme.

%% file: kernel.tex
\providecommand{\propnum}[1]{\tikz[baseline=(pn.base)]{\node[circle,fill=black,text=white,inner sep=0.7pt,font=\scriptsize\sffamily\bfseries] (pn) {#1};}}

Prior work on dense attention has shown that fusing the scoring,
softmax, and aggregation operations into a single kernel substantially improves
performance~\cite{dao2022flashattention, dao2024flashattention2}. Graph
attention is far sparser and thus even more memory bound~\cite{rahman2021fusedmm}.
We therefore fuse the SDDMM, the normalization, and the SpMM
of Algorithm~\ref{alg:fused2d} to avoid materializing intermediate results in GPU
memory.

In this section, we analyze the properties of the local block $\mathbf{A}[r,c]$ of the adjacency matrix on each GPU in distributed training.
We then present details of the kernel design.
We implement our kernel in Triton~\cite{tillet2019triton}.

\subsection{Analysis of GPU-local Adjacency Matrix}
\label{sec:kernel-motiv}

We observe three properties of local blocks of the adjacency matrix.
\propnum{1} \emph{Many rows hold only a few non-zeros (NNZ).} A block of the
$G_r \times G_c$ grid holds $|E|/G$ non-zeros over $|N|/G_r$ rows and $|N|/G_c$
columns, so the average number of non-zeros is $|E|/(|N|G_c)$ per row and $|E|/(|N|G_r)$ per column.
Both shrink as the grid grows. They also differ by a factor of $G_r/G_c$, so a
block can be sparse along one direction. On a $32 \times 4$ GPU grid, for
example, a row of an ogbn-products block holds 14 non-zeros, but a column
holds fewer than two.
\propnum{2} \emph{Many rows are empty.} When the local block is very small,
it holds fewer non-zeros. In our experiments, some blocks hold less
than 0.5 non-zeros per row on average, which means most of their rows hold none.
\propnum{3} \emph{The distribution of non-zeros across rows is highly skewed.}
Real graphs are \emph{skewed}, which means that a few rows have far more
non-zeros than the others (Section~\ref{sec:bg-llm}).
For example, on a 4$\times$4 grid, a row of an ogbn-products block holds 14
non-zeros on average, but some rows hold hundreds of non-zeros.

A straightforward kernel assigns each row to one program. In Triton, a
\emph{program} denotes a block of work, which is executed by one thread block.
This design fails on all three properties.
Under \propnum{1}, most programs handle only one or two non-zeros and are
latency bound. Rows with fewer non-zeros should instead share a program.
Under \propnum{2}, many programs find no work at all. The kernel should skip
empty rows rather than launch programs for them.
Under \propnum{3}, a few programs get most of the work. To handle
this load imbalance~\cite{pang2024rode, merrill2016merge}, the kernel must
split rows with many non-zeros.

\subsection{Design of the Attention Kernel}
\label{sec:kernel-lb}

\begin{figure}[h]
  \centering
  \includegraphics[width=\columnwidth]{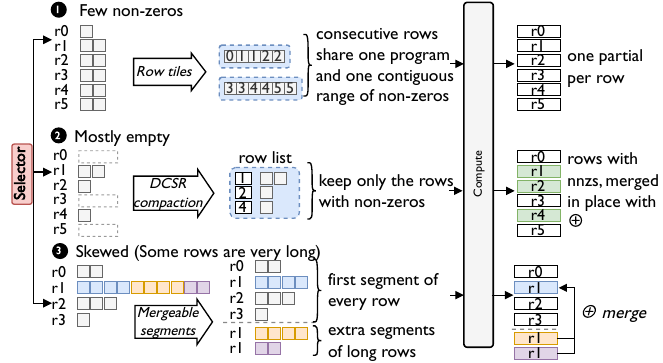}
  \caption{Overview of the kernel design. The three
  cases correspond to the three properties of Section~\ref{sec:kernel-motiv}.}
  \label{fig:kernel-overview}
\end{figure}

Next, we describe how our kernel handles the three properties of
Section~\ref{sec:kernel-motiv}. Figure~\ref{fig:kernel-overview} gives an
overview based on the compressed sparse row (CSR) structure.
The adjacency matrix does not change during training, therefore the
selector inspects it once and decides for each row which of the three
techniques apply.

\noindent\textbf{\propnum{1} Row tiles.} When the rows hold only a few
non-zeros, one program per row is inefficient, since every program pays a
fixed overhead to start and to load its row.
We therefore let $R_T = 16$ consecutive rows
share one program, which we call a \emph{row tile}. The program then pays the
overhead once for 16 rows. In Figure~\ref{fig:kernel-overview}~(\propnum{1}),
six short rows form two tiles of three rows each.

In the CSR format, the non-zeros of consecutive rows are contiguous, so the
program reads the non-zeros of its tile as one range. Inside a tile, the
program therefore has to record the row index of each non-zero. We use a one-hot
matrix $\mathbf{Z}$ for this, where $Z_{et} = 1$ if non-zero $e$ lies in row
$t$ of the tile. With $\mathbf{Z}$, the program computes
\begin{equation}
  \label{eq:tile}
  \mathbf{Q}_E = \mathbf{Z}\,\mathbf{Q}_T, \qquad
  \mathbf{acc}_T \mathrel{+}= \mathbf{Z}^\top \mathrm{diag}(\mathbf{p})\,\mathbf{V}_E .
\end{equation}
The first product gives every non-zero the query of its row, where
$\mathbf{Q}_T$ holds the queries of the $R_T$ rows. The second product adds
the weighted value of every non-zero to its row, where $\mathbf{V}_E$ holds
the gathered values and $\mathbf{p}$ the exponentiated scores.
These products add overhead. In our experiments, row tiles are faster than
one program per row when rows hold fewer than 3.5 non-zeros on average, so the
selector uses them only in this case.

\vspace{0.08in}
\noindent\textbf{\propnum{2} DCSR compaction.} When most rows of a block are
empty, a row tile would still visit these rows and write an empty partial for
each of them. We therefore build the tiles on the doubly compressed sparse row
(DCSR) format~\cite{buluc2008hypersparse}, whose row list keeps only the non-empty rows. In
Figure~\ref{fig:kernel-overview}~(\propnum{2}), three rows hold
non-zeros. Only these rows enter the row list and share a program, and the
program merges their partials directly into the reduce-scatter buffer.

\vspace{0.08in}
\noindent\textbf{\propnum{3} Mergeable segments.} Some rows hold far more
non-zeros than others. With one program per row, the programs of these long
rows run much longer than the rest, which causes load imbalance. We therefore
split every row with more than $N_S$ non-zeros into segments of at most $N_S$
non-zeros and assign one program to each segment. Each program computes the
partial of its segment, and a merge operator $\oplus$ combines the partials of
a row into its result (Equation~\ref{eq:merge}). Merging every row separately would require an additional pass over all
rows, although most rows consist of a single segment. To avoid this, the
first segment of every row writes its partial directly to the output slot,
and only the extra segments of long rows write to slots after all
rows. In Figure~\ref{fig:kernel-overview}~(\propnum{3}), the long row yields
three segments. The first segment remains in the slot of the row,
and $\oplus$ merges the other two into it.

\begin{algorithm}[h]
  \caption{Forward pass of the fused sparse attention kernel}
  \label{alg:kernel}
  \begin{algorithmic}[1]
  \Function{FusedAttnPartial}{segment $z$, head tile $\eta$}
  \sethlcolor{soul_1}
  \State \hl{$(i, e_0, e_1) \gets \mathrm{segment}[z]$} \Comment{row $i$, edges $[e_0, e_1)$}
  \State $\mathbf{q} \gets \mathbf{Q}[i, \eta]$; \ $\mathbf{acc} \gets \mathbf{0}$; \ $l \gets 0$; \ $m \gets -\infty$
  \For{edge tile $[e, e') \subset [e_0, e_1)$}
    \sethlcolor{soul_3}
    \State \hl{$j \gets \mathrm{col}[e : e']$; \ $t \gets \mathrm{etype}[e : e']$}
    \State \hl{$\mathbf{K}_j, \mathbf{V}_j \gets$ gather rows $j$ of $\mathbf{K}[:, \eta]$, $\mathbf{V}[:, \eta]$}
    \State \hl{$\mathbf{s} \gets \phi(\mathbf{q}, \mathbf{K}_j, t)$} \Comment{dot, gated, or biased}
    \sethlcolor{soul_2}
    \If{softmax}
      \State \hl{$m' \gets \max(m, \max \mathbf{s})$; \ $\mathbf{acc}, l \mathrel{*}= e^{m - m'}$}
      \State \hl{$\mathbf{p} \gets e^{\mathbf{s} - m'}$; \ $m \gets m'$}
    \Else
      \State \hl{$\mathbf{p} \gets \exp(\mathrm{clamp}(\mathbf{s}, -5, 5))$} \Comment{Exphormer}
    \EndIf
    \sethlcolor{soul_5}
    \State \hl{$\mathbf{acc} \mathrel{+}= \mathbf{p}^\top \mathbf{V}_j$; \ $l \mathrel{+}= \textstyle\sum \mathbf{p}$}
  \EndFor
  \State \textbf{Write} $(\mathbf{acc}, l, m)$ of segment $z$ \Comment{merged per row}
  \EndFunction
  \end{algorithmic}
\end{algorithm}

The techniques above decide how the non-zeros are assigned to programs. Next,
we describe the forward pass of the fused kernel under this design. As shown in Algorithm~\ref{alg:kernel},
each program processes one segment of a row for a group of heads $\eta$ (a
\emph{head tile}). It reads the row $i$ and the non-zeros $[e_0, e_1)$ of its
segment (\highlight{soul_1}{line 2}) and processes them in fixed-size groups
(\emph{edge tiles}). For each edge tile, it gathers the
key and value rows of its neighbors and scores each edge according to its
type (\highlight{soul_3}{lines 5--7}). The gather
covers all heads of the head tile, so the program reads each row only once. Then \highlight{soul_2}{lines 8--13} normalize the scores online.
Finally, it accumulates the weighted values
(\highlight{soul_5}{line 14}) and writes the unnormalized partial
$(\mathbf{acc}, l, m)$ of the segment (line 16).
As in the online softmax of
FlashAttention~\cite{dao2022flashattention}, the partials
$(\mathbf{acc}_a, l_a, m_a)$ of disjoint edge sets of a row merge into the
partial of their union. We write this merge as $\oplus$,
\begin{equation}
  \label{eq:merge}
  m = \max_a m_a, \quad
  \mathbf{acc} = \textstyle\sum_a e^{m_a - m}\,\mathbf{acc}_a, \quad
  l = \textstyle\sum_a e^{m_a - m}\, l_a .
\end{equation}
\gtd applies this operator at four levels, 1) across the edge tiles of a program,
2) across the segments of a long row, 3) across the sub-blocks
(Sections~\ref{sec:streamed} and~\ref{sec:ring}), and 4) across the
column blocks of a row group on different GPUs.

The backward pass computes
$\partial\mathbf{Q} = \partial\mathbf{S}\,\mathbf{K}$,
$\partial\mathbf{K} = \partial\mathbf{S}^\top \mathbf{Q}$, and
$\partial\mathbf{V} = \mathbf{P}^\top \partial\mathbf{O}$
(Figure~\ref{fig:gt}(b)). The gradient of a query sums over the non-zeros of
its row. The gradients of a key and a value, however, multiply with the
\emph{transposed} matrices, so they sum over their column.
Computing all three in row-wise programs would scatter $\partial\mathbf{K}$
and $\partial\mathbf{V}$ with one atomic addition per non-zero and feature,
which serializes the programs. We therefore split the backward pass into two passes.
The \emph{row pass} computes $\partial\mathbf{Q}$ and the gradients of the
edge-type parameters on the CSR structure with the three techniques above.
The \emph{column pass} uses the compressed sparse
column (CSC) structure to compute $\partial\mathbf{K}$ and $\partial\mathbf{V}$.
We write its kernel in a similar way to the CSR kernel in Section~\ref{sec:kernel-lb}.

%% file: model.tex
This section describes the performance, memory, and communication model that
\gtd uses to select the best configuration for a given graph and GPU
count. We divide the parallel method of Section~\ref{sec:design} into several
parallel strategies by the axes of the grid $(G_r, G_c, G_h)$ that they split:
\emph{head} $(1, 1, G)$, \emph{1D} $(G, 1, 1)$, \emph{1D + head}
$(G_r, 1, G_h)$, \emph{2D} $(G_r, G_c, 1)$, and \emph{2D + head}
$(G_r, G_c, G_h)$.

\subsection{Modeling Computation}
\label{sec:model-comp}

We first model the execution time of the fused sparse attention kernel,
which operates on the sparse block $\mathbf{A}[r,c]$ of each GPU. Since the
graph is extremely sparse, the kernel gathers a key and a value row for every
non-zero but performs only a few operations on them. We therefore expect the
kernel to be memory bound.

\begin{table}[h]
  \caption{Forward pass of the attention kernel on synthetic blocks with a
  fixed number of non-zeros per row.}
  \label{tab:ncu}
  \centering
  \begin{tabular}{rrrr}
    \toprule
    NNZ / row & DRAM (\%) & SM (\%) & Time / row (ns) \\
    \midrule
    1 & 13.0 & 52.1 & 9.6 \\
    4 & 27.7 & 49.1 & 10.3 \\
    16 & 65.4 & 36.6 & 15.0 \\
    64 & 83.8 & 23.1 & 47.0 \\
    128 & 86.5 & 23.4 & 90.5 \\
    \bottomrule
  \end{tabular}
\end{table}

To verify this expectation, we profile the forward pass of the kernel with
Nsight Compute on synthetic blocks in which every row holds
the same number of non-zeros. Table~\ref{tab:ncu} shows the results.
With 64 and 128 non-zeros per row, the kernel reaches
84\% and 87\% of the peak DRAM bandwidth, and its time per row almost doubles
from 47~ns to 91~ns, in proportion to the row length. Short rows, however, are not memory bound. With one and four non-zeros per row, the kernel takes almost the same
time per row. It also saturates neither the DRAM nor the SMs.
We attribute this fixed time to latency. Every program pays a fixed launch
overhead and the latency of its memory accesses, and a short row moves too few
bytes to hide them. The time of a
program is therefore bounded either by its latency or by the memory
bandwidth, whichever is larger. So, we model the kernel time as
\begin{equation}
\label{eq:kernel}
\rule[-1.9em]{0pt}{4.3em}\eqnmarkbox[color_1]{kT}{T} = \sum_{p} \max\Bigl( \eqnmarkbox[color_6]{kL}{L_p} ,\;
\frac{\eqnmarkbox[color_4]{kb}{M_p}}{\eqnmarkbox[color_2]{kw}{B}} \tikzmarknode{kp}{\Bigr)}\hspace{4.5em}
\end{equation}
\annotate[yshift=-.25em]{below,left}{kT}{kernel time}
\annotate[yshift=.5em]{above,left}{kL}{latency of program $p$}
\begin{tikzpicture}[overlay,remember picture,>=stealth,<-]
  \node[anchor=west,color=color_4!85,annotate equations/text,inner ysep=1pt] (kbl)
    at ($(kp.east |- kb.north) + (.8em,.35em)$) {bytes moved\eqnannotationstrut};
  \draw[color=color_4,annotate equations/arrow] (kb.north) |- ([xshift=-.3ex] kbl.west);
  \node[anchor=west,color=color_2!85,annotate equations/text,inner ysep=1pt] (kwl)
    at ($(kp.east |- kw.south) + (.8em,-.35em)$) {memory bandwidth\eqnannotationstrut};
  \draw[color=color_2,annotate equations/arrow] (kw.south) |- ([xshift=-.3ex] kwl.west);
\end{tikzpicture}

\noindent The bytes of a program follow from the rows it reads and writes
\begin{equation}
\label{eq:bytes}
\rule[-2.2em]{0pt}{5.2em}M_p = \eqnmarkbox[color_3]{bw}{2b\,\mathcal{H}d_h} \times \bigl( \eqnmarkbox[color_5]{bd}{n_p} + \eqnmarkbox[color_6]{bc}{\gamma} \bigr)
\end{equation}
\annotate[yshift=.5em]{above,left}{bw}{a key and a value row}
\annotate[yshift=.5em]{above,right}{bd}{non-zeros of program $p$}
\annotate[yshift=-.25em]{below,right}{bc}{its own rows}

\begin{table*}[t]
  \caption{Per-GPU cost of one attention layer in every strategy.
  $\mathcal{E}$, $\mathcal{R}$, $\mathcal{C}$, and $\mathcal{H}$ are the
  non-zeros, rows, columns, and heads of the block of one attention kernel. The
  ring, 1D, and 2D rows list the $\mathbf{X}$ form, and the 1D + head and
  2D + head rows list the $\mathbf{K}\mathbf{V}$ form. With $G_h = 1$ and
  without the $4|N|d\,b/G$ term, the latter rows give the $\mathbf{K}\mathbf{V}$
  form of 1D and 2D.}
  \label{tab:cost}
  \centering
  \setlength{\tabcolsep}{4pt}
  \sbox0{%
  \begin{tabular}{lccccccll}
    \toprule
    & \multicolumn{6}{c}{Computation (Section~\ref{sec:model-comp})} & Communication (Section~\ref{sec:model-comm}) & Memory (Section~\ref{sec:model-mem}) \\
    \cmidrule(lr){2-7} \cmidrule(lr){8-8} \cmidrule(lr){9-9}
    Parallel strategy & $\mathcal{E}$ & $\mathcal{R}$ & $\mathcal{C}$ & $\mathcal{H}$ & Kernels & Limit & Forward collective bytes $M$ & Gathered elements saved \\
    \midrule
    Ring $(G, 1, 1)$ & $|E|/G^2$ & $|N|/G$ & $|N|/G$ & $H$ & $G$ & -- & $|N|d\,b\,(G-1)/G$ in $G-1$ dependent hops & none (one chunk in flight) \\
    Head $(1, 1, G)$ & $|E|$ & $|N|$ & $|N|$ & $H/G$ & 1 & $G \leq H$ & $4|N|d\,b/G$ & $3|N|d/G$, plus the whole graph \\
    1D $(G, 1, 1)$ & $|E|/G$ & $|N|/G$ & $|N|$ & $H$ & 1 & -- & $|N|d\,b$ & $|N|d\,(3 + 2/G)$ \\
    1D + head $(G_r, 1, G_h)$ & $|E|/G_r$ & $|N|/G_r$ & $|N|$ & $H/G_h$ & 1 & $G_h \leq H$ & $4|N|d\,b/G + 2|N|d\,b/G_h$ & $|N|d\,(2 + 1/G_r)/G_h$ \\
    2D $(G_r, G_c, 1)$ & $|E|/G$ & $|N|/G_r$ & $|N|/G_c$ & $H$ & 1 & -- & $|N|d\,b\,(1/G_c + 1/G_r) + |N|(d{+}H)\,b/G_r$ & $|N|d\,(3/G_c + 2/G_r)$ \\
    2D + head $(G_r, G_c, G_h)$ & $|E|/(G_r G_c)$ & $|N|/G_r$ & $|N|/G_c$ & $H/G_h$ & 1 & $G_h \leq H$ & $4|N|d\,b/G + 2|N|d\,b\,(1/G_c + 1/G_r)/G_h$ & $|N|d\,(2/G_c + 1/G_r)/G_h$ \\
    \bottomrule
  \end{tabular}}%
  \resizebox{\textwidth}{!}{\usebox0}
\end{table*}

\noindent For every non-zero, a program gathers a key row $\mathbf{k}_j$
and a value row $\mathbf{v}_j$ of $\mathcal{H}d_h$ elements with $b$ bytes
each. It also reads and writes its own rows, which the factor $\gamma$
counts. $B$ is the HBM bandwidth, and $L_p$ is the latency of program $p$.
The backward passes show a similar trend, so we model them in the same
way.

Table~\ref{tab:cost} (left) lists the block that one kernel processes in
every strategy, which gives the inputs of Equations~\ref{eq:kernel}
and~\ref{eq:bytes}. $\mathcal{E}$ and $\mathcal{R}$ determine the programs
and their $n_p$ (Section~\ref{sec:kernel-lb}), and $\mathcal{H}$ determines
the bytes per non-zero. For example, a kernel of the 2D strategy
$(G_r, G_c, 1)$ processes $|E|/G$ non-zeros over $|N|/G_r$ rows for all $H$
heads, and each non-zero moves $2bHd_h$ bytes. Since real graphs
are skewed (Section~\ref{sec:kernel-motiv}), we use the actual distribution
of the non-zeros over these rows to obtain the kernel time.

\begin{figure}[h]
  \centering
  \includegraphics[width=\columnwidth]{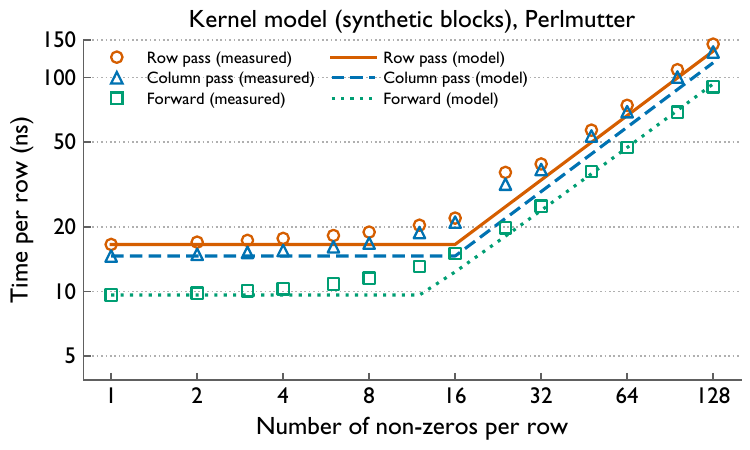}
  \caption{Time per row of the kernels on synthetic blocks. Markers are
  measurements, and lines are Equation~\ref{eq:kernel}.}
  \label{fig:kmodel}
\end{figure}

To verify this model, we evaluate the kernel on the same synthetic blocks while we
vary the number of non-zeros per row. Figure~\ref{fig:kmodel} shows the measured
time as markers and Equation~\ref{eq:kernel} as lines. The
horizontal part is the latency floor $L$, which a short row pays
however few non-zeros it holds. The sloped part is the data movement time
$M_p/B$, which dominates once a row holds enough non-zeros. The results show
that our computation model matches the measurements in both the forward and the
backward pass.

\vspace{0.08in}
\noindent\textbf{Dense operations.} The dense matrix multiplications of a GT
layer, such as the projections, are compute bound in our
experiments. A GEMM of an $n_1 \times n_2$
matrix with an $n_2 \times n_3$ matrix performs $2 n_1 n_2 n_3$ floating-point
operations, so we predict its
time~\cite{megatronlm-2,isaevsc23} as
\begin{equation}
\label{eq:gemm}
T_{\mathrm{GEMM}} = \frac{2 n_1 n_2 n_3}{F}
\end{equation}
\noindent where $F$ is the achieved throughput. $F$ depends on the shape of the
GEMM, and we obtain it by linear interpolation over several measured shapes.
Element-wise operations, such as normalization and activation, are
memory bound. We predict their time from the bytes they read and write at the
measured element-wise bandwidth.

\subsection{Modeling Communication}
\label{sec:model-comm}

As shown in Table~\ref{tab:cost} (middle), each GPU of the 1D strategy gathers a tensor of
$|N|d\,b$ bytes in the forward pass of one attention layer at any $G$, since its
column block covers all $|N|$ nodes. The 2D strategy gathers the column block
across the column group and the row block across the row group, which shrinks
these bytes to $|N|d\,b\,(1/G_c + 1/G_r)$, and it reduce-scatters the partials
across the row group. The head axis adds $4|N|d\,b/G$ bytes for the
all-to-alls of the head group and gathers narrower head slices. The streamed
variant moves the same bytes as 2D in $n_{sub}$ pieces, and the ring passes one
chunk of $|N|/G$ rows through $G-1$ dependent hops.

To turn these bytes into time, we use the latency--bandwidth
($\alpha$--$\beta$) cost model that is standard in distributed deep
learning~\cite{hockney1994communication,thakurimproving2003,rabenseifneroptimization2004,singh:sc2024}.
A collective of kind
$\kappa$ (all-gather, reduce-scatter, or all-to-all) runs over a group of $g$
GPUs with layout $\ell$ and exchanges a tensor of $M$ bytes per GPU
(Table~\ref{tab:cost}). A GPU holds $1/g$ of this tensor itself and receives
the other $(g-1)/g$ from the group. The collective thus takes
\begin{equation}
\label{eq:coll}
\rule[-2.8em]{0pt}{6.2em}\eqnmarkbox[color_1]{a}{T_{\kappa}} = \eqnmarkbox[color_6]{d}{\alpha_{\kappa,\ell}} + \frac{g - 1}{g} \times \frac{\eqnmarkbox[color_4]{c}{M}}{\eqnmarkbox[color_2]{b}{\beta_{\kappa,\ell}}}
\end{equation}
\annotate[yshift=-.25em]{below,left}{a}{time}
\annotate[yshift=.5em]{above,left}{d}{latency}
\annotate[yshift=.5em]{above,right}{c}{tensor bytes}
\annotate[yshift=-.25em]{below,right}{b}{bandwidth of the layout}

\noindent where $\alpha_{\kappa,\ell}$ is the latency and
$\beta_{\kappa,\ell}$ the bandwidth.

This model also decides between the two forms of gathering
(Section~\ref{sec:fused2d}). On a few GPUs, a collective moves large chunks
and the bandwidth term dominates, so the $\mathbf{X}$ form is faster, since it
gathers half the bytes of the $\mathbf{K}\mathbf{V}$ form. On many GPUs, the
chunks are small and the latency dominates. Halving the bytes then saves
little, whereas every GPU of the $\mathbf{X}$ form still projects the whole
gathered block, so the $\mathbf{K}\mathbf{V}$ form is faster.

\begin{table}[h]
  \caption{Measured bandwidth (GB/s of received bytes) of the three
  collectives by group layout on Perlmutter.}
  \label{tab:bw}
  \centering
  \resizebox{\columnwidth}{!}{
  \begin{tabular}{lrrr}
    \toprule
    Layout (GPUs per node $\times$ nodes) & All-gather & Reduce-scatter & All-to-all \\
    \midrule
    4 $\times$ 1 (one compute node)   & 187 & 200 & 173 \\
    1 $\times$ \{2, 4\} & 14.8--16.4 & 16.4--16.7 & 15.2--15.5 \\
    2 $\times$ \{2, 4\} & 33.7--33.9 & 33.5--34.0 & 18.3--24.9 \\
    4 $\times$ \{2, 4\} & 70.2--70.6 & 69.3--69.7 & 13.9--24.4 \\
    \bottomrule
  \end{tabular}
  }
\end{table}

Each collective has its own $\beta$, and the value also depends on how the
group spans the compute nodes. To capture the network of our cluster, we benchmark
all-gather, reduce-scatter, and all-to-all with nccl-tests~\cite{nccl-tests} on
every group layout and interpolate the measured size curves.
Table~\ref{tab:bw} lists a subset of the results.
All-to-all is the slowest of the three collectives once its group crosses
compute nodes. We therefore put the head group, which runs the
all-to-alls, on the innermost ranks so that it stays inside a compute node
(Section~\ref{sec:head}).
The row group comes next, and the column group crosses compute nodes.
For the steps that overlap communication with computation
(Section~\ref{sec:overlap}), we take the maximum of the communication time
and the computation time.

\vspace{0.08in}
\noindent\textbf{Sparse collectives.}
A sparse collective (Section~\ref{sec:sparsecomm}) uses an all-to-all-v to send
only the rows that the receiving GPU needs. We call the fraction of the rows
that a GPU needs the share $\sigma$. A GPU needs the row of a node only if its block holds
at least one non-zero in the column of this node. Consider a node whose column of
the attention matrix holds $\delta$ non-zeros. If the non-zeros
are uniformly distributed, each of these non-zeros falls into the
row block of a given GPU with probability $1/G_r$, so the GPU needs this node
with probability $1 - (1 - 1/G_r)^{\delta}$. The share is the average of this
probability over all nodes, $\sigma = 1 - \mathbb{E}[(1 - 1/G_r)^{\delta}]$.
Real graphs have heavy degree tails, so we draw $\delta$ from a
negative binomial distribution, and we fit its dispersion once per graph to
the exact shares of a few grids. At runtime, \gtd obtains the exact share of
every group when it builds the index sets. We then model a sparse
collective as an all-to-all of $\sigma M$ bytes with Equation~\ref{eq:coll}, plus the
time $T_{\mathrm{pack}}$ to pack and unpack the rows in GPU memory. For every
gather and reduce-scatter, \gtd then takes
\begin{equation}
T = \min\bigl(T_{\mathrm{a2a}}(\sigma M) + T_{\mathrm{pack}},\; T_{\kappa}(M)\bigr)
\end{equation}

\subsection{Modeling Memory Usage}
\label{sec:model-mem}

A configuration is only useful if it fits in GPU memory, so we also predict
the peak memory of every configuration. The peak occurs when the backward
pass starts, since a GPU then still holds the tensors that the forward pass
saved in every layer. We therefore model the peak memory as
$U_{\mathrm{peak}} = U_{\mathrm{base}} + U_{\mathrm{own}} + U_{\mathrm{gather}} + U_{\mathrm{bwd}}$
where $U_{\mathrm{base}}$ covers the graph structures, the input
features, and the parameters. $U_{\mathrm{own}}$ and $U_{\mathrm{gather}}$
are the tensors that the layers save on the $|N|/G$ owned rows and on the
gathered rows, and $U_{\mathrm{bwd}}$ is the transient of the backward pass
of one layer.

Every strategy saves the same tensors on its $|N|/G$ owned rows, so
$U_{\mathrm{own}}$ shrinks as $1/G$ everywhere. The strategies therefore differ
mainly in $U_{\mathrm{gather}}$. Table~\ref{tab:cost} lists the gathered elements that a layer
saves. A 1D layer gathers all $|N|$ nodes and saves more than $3|N|d$ elements,
which does not shrink with $G$. A 2D layer gathers only its row block and its
column block, so its $|N|d\,(3/G_c + 2/G_r)$ elements shrink along both axes of
the grid. The head axis divides the gathered elements further by $G_h$, since
a GPU keeps only head slices of width $d/G_h$. However, it does not shrink the graph
structure of a block. The ring and the streamed layer hold one chunk
or one sub-block at a time and save no gathered tensor.

\subsection{Unified Model and Configuration Selection}
\label{sec:model-sel}

We combine the predicted computation and communication times of all layers to
estimate the epoch time of each configuration, and we add a fixed cost per
step for the remaining work, such as the loss and the optimizer. For the
given number of GPUs, we enumerate candidate configurations, each of which
combines a grid shape from Table~\ref{tab:cost} with the options of
Section~\ref{sec:design}.

\begin{figure}[h]
  \centering
  \includegraphics[width=0.49\columnwidth]{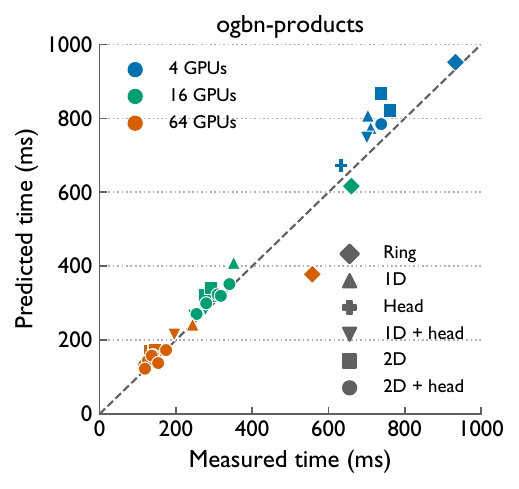}
  \includegraphics[width=0.49\columnwidth]{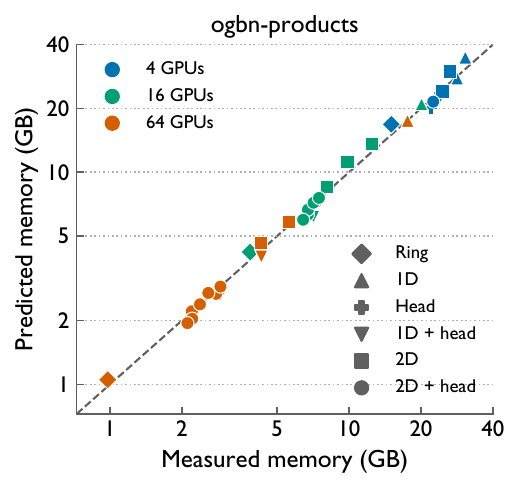}
  \caption{Predicted vs.\ measured epoch time (left) and peak memory per GPU
  (right) on ogbn-products. Colors mark the number of GPUs, and shapes mark the
  strategy.}
  \label{fig:model-val}
\end{figure}

Figure~\ref{fig:model-val} shows the validation of the model on ogbn-products
with 4--64 GPUs. As shown in the left figure, the model predicts the epoch time with an average error of 10\%. In
addition, it always picks a configuration within 2\% of the fastest one.
As shown in the right figure, it predicts the peak memory of all six strategies
with an average error of 6\%. In practice, we select the fastest
configuration that fits in memory on the given hardware.

The model also demonstrates that no single strategy is the fastest in all
settings. 1) Inside one compute node with $G \leq H$, the head parallelism is the fastest.
2) On a few compute nodes, the 1D + head is the fastest, as on 16 GPUs here
and on 8 to 32 GPUs in Section~\ref{sec:res-time}.
3) At large scale and on large graphs, the 2D + head strategy is the
fastest. Its best grids roughly balance $G_r$ and $G_c$.
4) The ring serves only as the fallback when nothing else fits in memory.

%% file: setup.tex
Below, we provide details of the experimental setup used to evaluate \gtd,
including the platform, the datasets and models, and the frameworks and
strategies we compare against.

\subsection{Platform}

Our experiments were conducted on Perlmutter at NERSC~\cite{perlmutter}.
Each GPU node of Perlmutter has four
NVIDIA A100 GPUs connected by NVLink 3 and four HPE Slingshot~11 network
interfaces~\cite{slingshot} with an injection bandwidth of 25~GB/s each.
We use PyTorch~2.8.0~\cite{paszke2019pytorch} with CUDA~12.8,
NCCL~2.27.3, and Triton~3.4.0. The PyG baselines
use PyTorch Geometric 2.6.1~\cite{pytorchgeometric}.

\subsection{Datasets and Models}

\begin{table}[h]
  \caption{Graph datasets.}
  \label{tab:datasets}
  \centering
  \resizebox{\columnwidth}{!}{
  \begin{tabular}{lrrrrr}
    \toprule
    Dataset & \# Nodes & \# Edges & \# Features & \# Classes \\
    \midrule
    ogbn-arxiv      & 169,343     & 2.3M & 128 & 40 \\
    Reddit          & 232,965     & 114.6M & 602 & 41 \\
    ogbn-products   & 2,449,029   & 123.7M & 100 & 47 \\
    ogbn-papers100M & 111,059,956 & 3.2B & 128 & 172 \\
    \bottomrule
  \end{tabular}
  }

\end{table}

We conduct experiments on four graph datasets of varying sizes, as shown in
Table~\ref{tab:datasets}. Reddit~\cite{graphsage} is a common graph learning
dataset. The other three datasets are part of the Open Graph
Benchmark (OGB)~\cite{ogb}. The ogbn-arxiv dataset is a citation network of
arXiv papers. The ogbn-products dataset depicts the product co-purchasing
network of Amazon, where an edge indicates that two products are purchased
together. The ogbn-papers100M dataset represents the Microsoft Academic Graph,
where nodes are papers and edges indicate citations. We use the official OGB
splits and the standard Reddit split. In addition, we use two small graphs,
Computers and Physics~\cite{shchur2018pitfalls}, only to verify the
correctness of our implementation. We use 4 layers of width 128 with
8 heads ($d_h = 16$).

\subsection{Frameworks and Strategies for Comparison}
\label{sec:setup-cmp}

\noindent\textbf{Lin et al.} Since the implementation of Lin et
al.~\cite{lin2026dac} is not available, we reimplement their two strategies
on our kernels and sparsity-aware communication. GP-AG is the $\mathbf{K}\mathbf{V}$ form of the 1D grid
$(G,1,1)$, and GP-A2A is the head grid $(1,1,G)$ with $G \leq H$.

\noindent\textbf{TorchGT.} The released code of
TorchGT~\cite{zhang2024torchgt} replaces edges of the graph with random dense
blocks, which changes the real topology, and it uses its own random split of
the nodes instead of the official splits. For accuracy, we run the
released code on the official splits. For the performance comparison, we
adapt \gtd to the split of TorchGT and compare with two versions of TorchGT,
the released code and the code with the random replacement turned off, which
runs on the real topology. TorchGT parallelizes only the head axis, so this
comparison uses 32 heads of dimension 4, which lets TorchGT run on up to 32
GPUs.

\vspace{0.08in}
\noindent\textbf{Kernel comparison.} We compare our fused kernel with three
implementations of sparse attention. 1) PyG is the gather and scatter
implementation of PyTorch Geometric.
2) DF-GNN~\cite{liu2024dfgnn} provides fused attention kernels in CUDA.
DF-GNN offers several kernel variants, and we report the fastest variant.
3) Fused3S~\cite{li2025fused3s} provides fused attention kernels on tensor cores.
It implements only the forward pass and takes
$\mathbf{Q}$, $\mathbf{K}$, and $\mathbf{V}$ in half precision (FP16),
whereas PyG and DF-GNN run in single
precision. We therefore run our kernel both in single precision and in
half-precision. We run Fused3S in the recommended
configuration. All tests use one A100 GPU. We run each kernel 3 times as a
warm-up and then report the mean time of 10 runs.

%% file: results.tex
In this section, we compare \gtd's accuracy with PyG implementations.
We then evaluate the performance of the attention kernel.
Finally, we compare its training time and strong scaling.

\subsection{Validating the \gtd Implementation}
\label{sec:res-acc}

\begin{table}[h]

  \caption{Test accuracy of \gtd. In
  parentheses, we compare with a PyG implementation with the same hyperparameters.}
  \label{tab:acc}
  \centering
  \resizebox{\columnwidth}{!}{
  \begin{tabular}{lccccc}
    \toprule
    Model & Computers & Physics & ogbn-arxiv & Reddit & ogbn-products \\
    \midrule
    Exphormer~\cite{shirzad2023exphormer} & 91.56 (91.56) & 97.04 (97.07) & 71.50 (71.28) & 96.95 & 76.12 \\
    UniMP~\cite{shi2021unimp} & 90.35 (89.94) & 96.74 (96.81) & 71.43 (71.36) & 96.38 & 80.63 \\
    GraphTransformer~\cite{dwivedi2020gt} & 89.15 (89.08) & 96.68 (96.68) & 71.29 (71.37) & 95.83 & 73.42 \\
    \midrule
    TorchGT~\cite{zhang2024torchgt}$^\ast$ & -- & -- & 57.3 & -- & 53.1 \\
    \bottomrule
  \end{tabular}
  }
\end{table}

First, we verify the correctness of our implementation. As described in
Section~\ref{sec:design}, our optimizations target general graph
attention and do not depend on a particular model. We implement three
popular GT models in \gtd and compare them with PyG implementations.
Table~\ref{tab:acc} lists the test accuracy, with the accuracy of PyG in
parentheses. \gtd matches the test accuracy of PyG on every graph.
On Reddit and ogbn-products, the PyG implementations of UniMP and
GraphTransformer run out of memory on a single GPU, whereas \gtd trains these
models on the whole graph.

Although TorchGT reports high accuracy on its own random split of the
nodes~\cite{zhang2024torchgt}, it reaches only 57.3\% on ogbn-arxiv and 53.1\%
on ogbn-products on the commonly used official splits, far below the
accuracy of \gtd. We attribute this gap to its random dense blocks, which
change the topology of the graph.

\subsection{Performance of the Attention Kernel}
\label{sec:kernel-res}

\begin{figure}[h]
  \centering
  \includegraphics[width=\columnwidth]{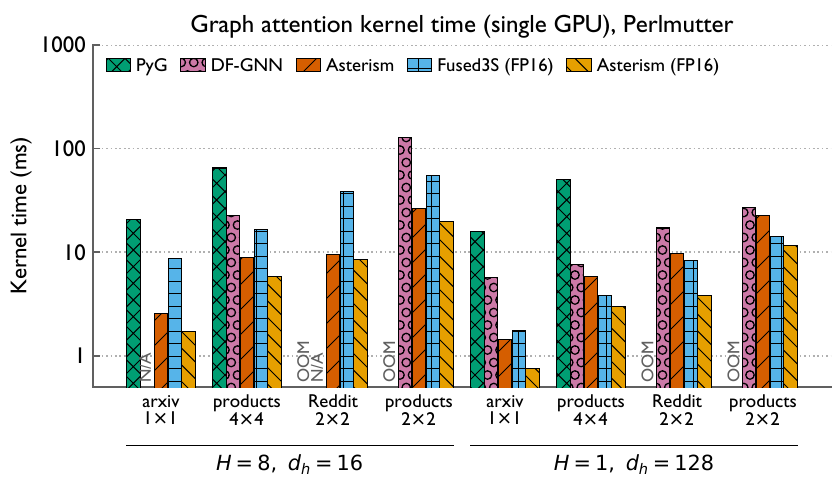}
  \caption{Kernel time of graph attention on a single GPU, for
  $H$ heads of dimension $d_h$. A label such as products 4$\times$4 denotes the
  block of one GPU on a 4$\times$4 grid.
  PyG runs out of memory at OOM, and DF-GNN has no kernel variant
  that returns the correct output at N/A.}
  \label{fig:kernel}
\end{figure}

Figure~\ref{fig:kernel} compares the kernel time of graph attention in \gtd
with PyG, DF-GNN, and Fused3S. We test $H = 8$ heads with
$d_h = 16$, the configuration of our training runs. In single precision, our
kernel is 7.3--8.1$\times$ faster than PyG and 2.6--4.9$\times$ faster than
DF-GNN. On ogbn-arxiv and Reddit, the long rows
exceed the shared memory that the fastest variant of DF-GNN uses, and its
variant for long rows supports only head dimensions that are multiples of 32.
DF-GNN therefore does not run on these two blocks.
Fused3S takes half-precision inputs, which halve the bytes that a kernel
reads for $\mathbf{Q}$, $\mathbf{K}$, and $\mathbf{V}$. Even in single
precision, our kernel is 1.9--4.1$\times$ faster than Fused3S, and on the
same half-precision inputs it is 2.8--5.1$\times$ faster. This is because
Fused3S handles one head per call and thus traverses the mask once per head,
whereas our kernel processes a group of heads at once. We also test the
single-head attention that the Fused3S paper evaluates, here with
$d_h = 128$. Our kernel is 1.2--2.3$\times$ faster there on the same
half-precision inputs.
These results show that our kernel effectively accelerates graph attention.

\subsection{Breakdown of the per-Epoch Performance}
\label{sec:res-comm}

\begin{figure}[h]
  \centering
  \includegraphics[width=\columnwidth]{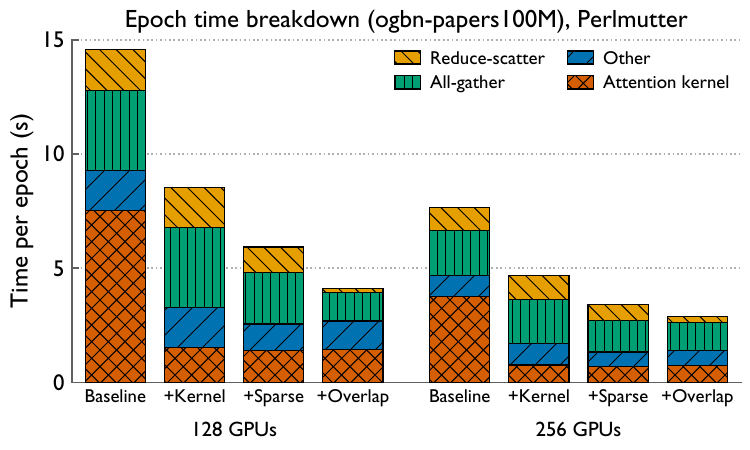}
  \caption{Breakdown of the epoch time on ogbn-papers100M. The baseline
  computes the attention with PyTorch. +Kernel adds our fused
  kernel, +Sparse adds the sparsity-aware communication, and +Overlap adds the
  overlap.}
  \label{fig:opt-breakdown}
\end{figure}

\begin{figure*}[t]
  \centering
  \includegraphics[width=0.33\textwidth]{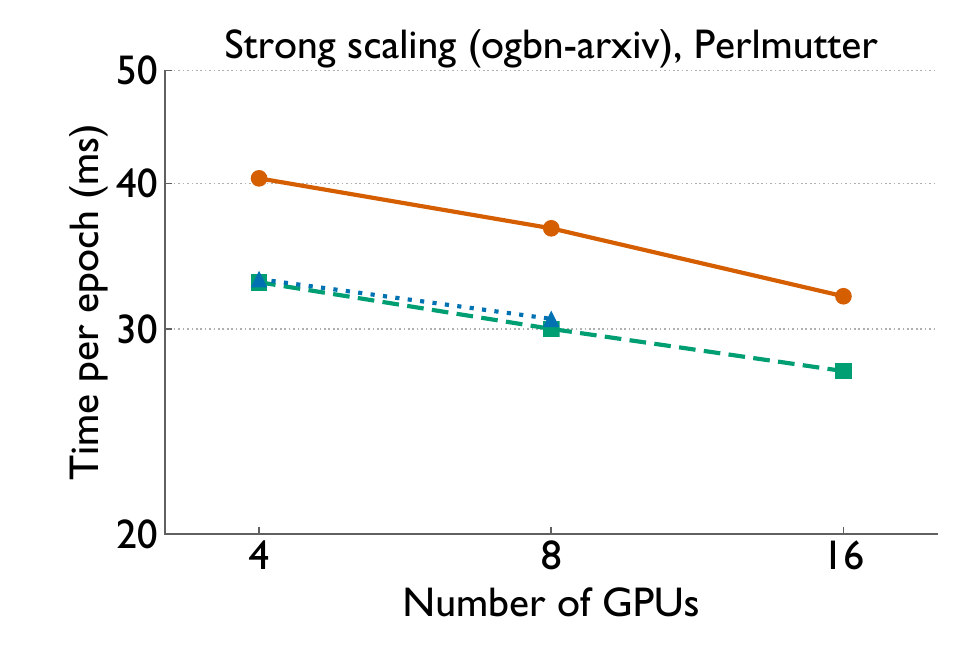}
  \includegraphics[width=0.33\textwidth]{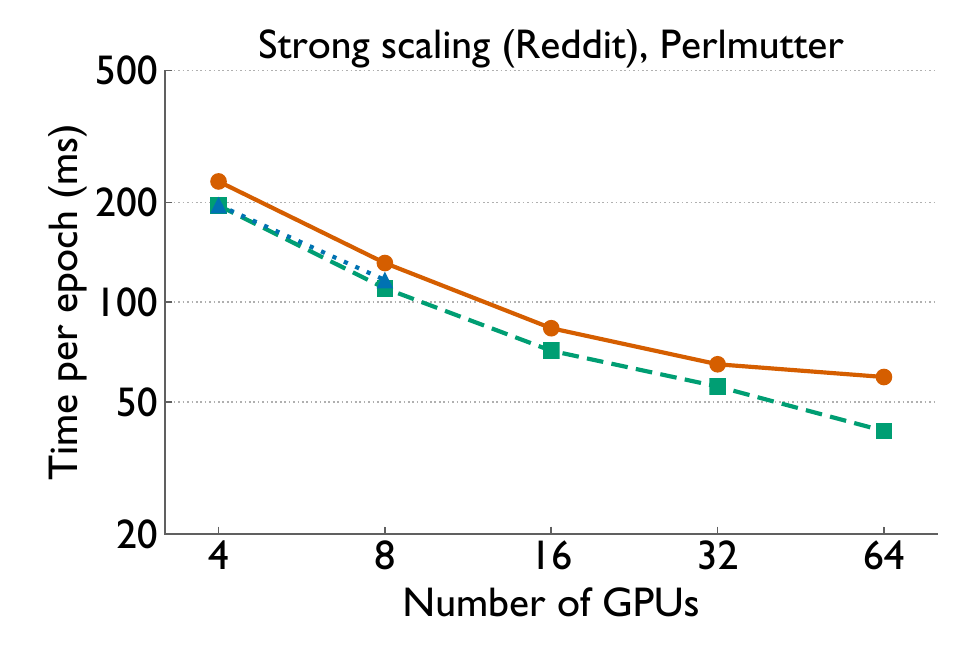}
  \includegraphics[width=0.33\textwidth]{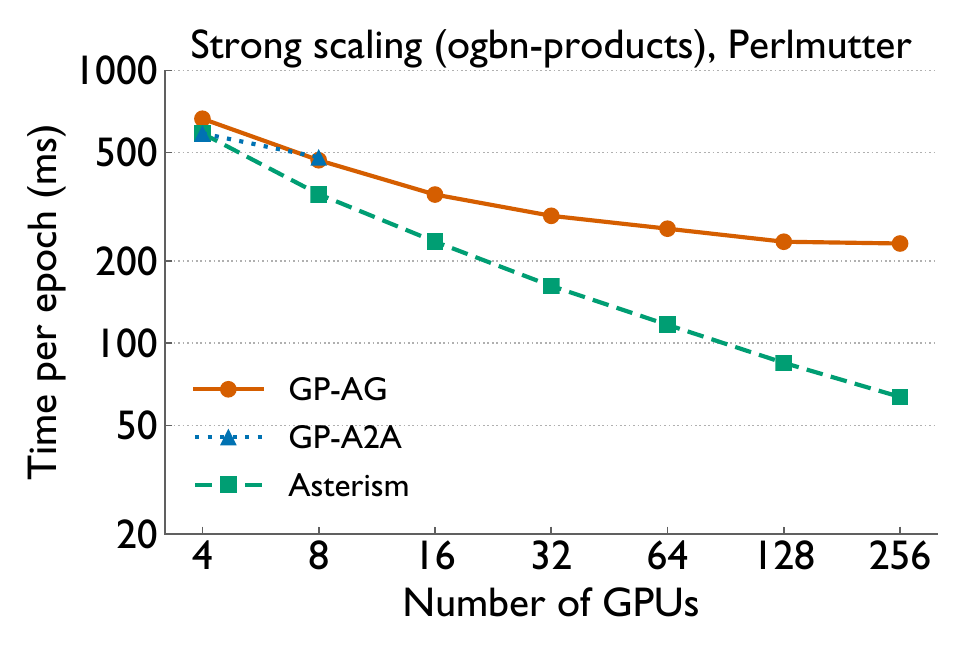}
  \caption{Time per epoch of \gtd, GP-AG, and GP-A2A on Perlmutter. \gtd runs
  the configuration that the performance model picks, and GP-A2A needs
  $G \leq H = 8$.}
  \label{fig:epoch-time}
\end{figure*}

Figure~\ref{fig:opt-breakdown} breaks down the epoch time on
ogbn-papers100M with 128 and 256 GPUs. In each group, the leftmost bar shows
the baseline implementation with PyTorch.
The second bar replaces attention computation with our fused kernel
(Section~\ref{sec:kernel}), which reduces the attention time by
4.9$\times$. The graph is very sparse, so a GPU needs
only about half of the rows of its column block.
The third bar adds the sparsity-aware communication (Section~\ref{sec:sparsecomm}),
which shrinks both the all-gather and the reduce-scatter. It also reduces the computation, since
each process only needs to project the rows that it receives.
The fourth bar adds the communication-computation overlap (Section~\ref{sec:overlap}),
which further reduces the communication time.
Together, the three optimizations reduce the epoch time by 3.5$\times$ on 128 GPUs
and by 2.7$\times$ on 256 GPUs. For relatively dense graphs such as ogbn-products,
sparsity-aware communication yields no performance gain. In this case, the
overlap of communication and computation still provides speedups.

\subsection{Comparison with Other Frameworks}
\label{sec:res-time}

Next, we compare \gtd with GP-AG and GP-A2A, the two parallel strategies of
Lin et al.~\cite{lin2026dac}, as shown in Figure~\ref{fig:epoch-time}.
Both strategies run on our kernels (Section~\ref{sec:setup-cmp}),
so this comparison shows only the efficiency of the parallel strategies.
On 4 GPUs, the model picks pure head parallelism,
and it runs up to 1.2$\times$ faster than GP-AG. GP-A2A
cannot use more GPUs than heads, so it stops at 8 GPUs. On 8 GPUs, the model
selects 1D + head as the best configuration, which runs
1.3$\times$ faster than GP-AG and 1.4$\times$ faster than GP-A2A on
ogbn-products.
As the results on Reddit and ogbn-products show, GP-AG stops scaling on a
large number of GPUs. In contrast, \gtd picks 2D + head grids on
ogbn-products from 64 GPUs on and achieves a 3.7$\times$ speedup over GP-AG on 256 GPUs.

\begin{figure}[h]
  \centering
  \includegraphics[width=0.49\columnwidth]{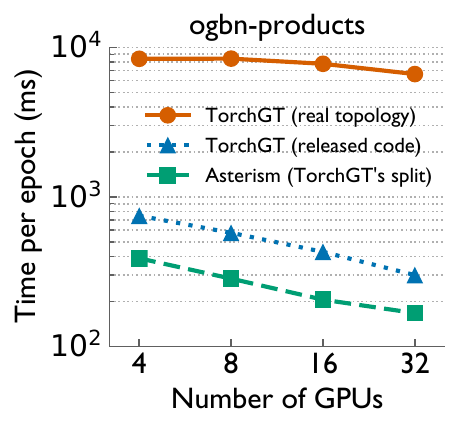}
  \includegraphics[width=0.49\columnwidth]{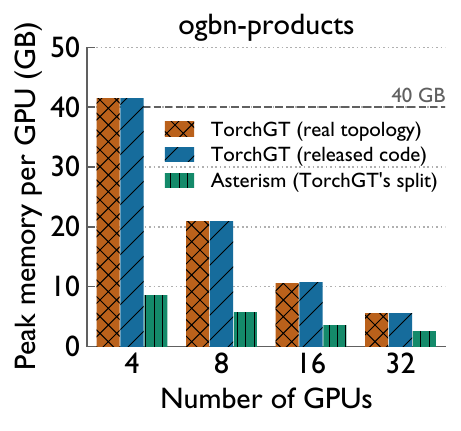}
  \caption{Time per epoch (left) and peak memory per GPU (right) of \gtd and
  TorchGT on ogbn-products. TorchGT runs out of memory on four A100 40~GB GPUs, so
  both systems run on A100 80~GB GPUs at that point.}
  \label{fig:vs-torchgt}
\end{figure}

Finally, we compare with TorchGT on ogbn-products. TorchGT trains in an
inductive setting on its own split, instead of the transductive setting
common in GNN and GT training. For a fair comparison, we run \gtd in
the same setting as TorchGT, so both systems train on the same batches.
As shown in Figure~\ref{fig:vs-torchgt}, \gtd runs 1.8--2.1$\times$ faster than the released code of
TorchGT, although TorchGT's random dense blocks turn the sparse computation into a
dense one and thus overstate the performance of TorchGT. For reference, we
also measure TorchGT with the random replacement turned off (orange), which
runs on the real topology. In addition, our parallelization needs
2.2--4.9$\times$ less memory per GPU than TorchGT.

\subsection{Strong Scaling}
\label{sec:res-scaling}

\begin{figure}[h]
  \centering
  \includegraphics[width=\columnwidth]{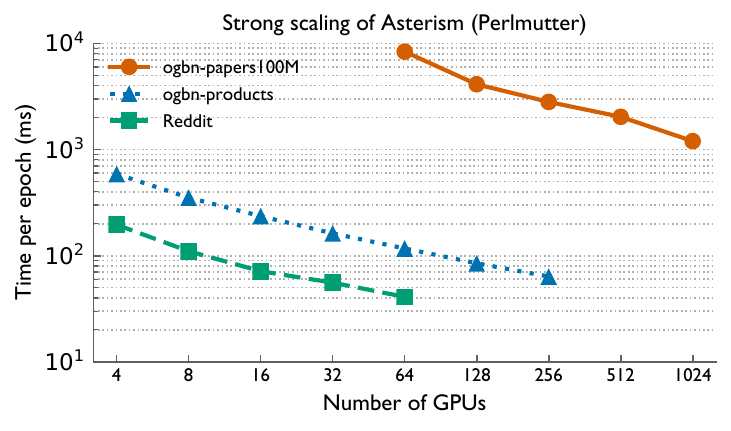}
  \caption{Strong scaling of \gtd on Perlmutter.}
  \label{fig:scaling}
\end{figure}

Figure~\ref{fig:scaling} shows the strong scaling of \gtd.
On ogbn-products, the epoch
time falls from 588~ms on 4 GPUs to 64~ms on 256 GPUs, a 9.2$\times$ speedup.
Reddit scales 4.8$\times$ from 4 to 64 GPUs.
With our 3D hybrid parallelism, \gtd was able to train on the ogbn-papers100M
dataset. To the best of our knowledge, this is the first full-graph sparse GT
training on a graph with more than 100 million nodes and billions of edges.
Its epoch time falls from 8.4~s on 64 GPUs to 1.2~s on 1,024 GPUs.
To the best of our
knowledge, this is also the first GT trained on more than 1,000 GPUs. We
believe that \gtd paves the way for GT training on even larger graphs.

%% file: conc.tex
Graph transformers bring adaptive, long-range attention to graph learning, but
on large graphs their training exceeds the memory of a single GPU, and the
existing parallel strategies scale poorly. In this paper, we
present \gtd, a framework for distributed full-graph training of sparse GTs.
We propose 2D graph attention and
combine it with head parallelism into a 3D hybrid parallel scheme, which
reduces both the training time and the memory usage as the number
of GPUs grows. We further explore sparsity-aware communication and the overlap
of communication and computation. For the computation, we design a fused
attention kernel and optimize it for highly sparse and skewed graphs. No
single strategy is the fastest at every scale, so we develop a performance and
memory model that selects the best configuration for the given graph and
number of GPUs. On Perlmutter, \gtd runs up to 3.7$\times$ faster than the
parallel strategies of prior work. To the best of our
knowledge, this is the first full-graph sparse GT training on a graph with
more than 100 million nodes and on more than a thousand GPUs.

%% file: ack.tex
This material is based upon work supported in part by the National Science
Foundation under Grant No.~2047120. This material is based upon work supported
in part by the U.S.~Department of Energy (DOE), Office of Science, Office of
Biological and Environmental Research, as part of the Genesis Mission National
Science and Technology Challenges under Award Number DESC0026824.  This
research used resources of the National Energy Research Scientific Computing
Center (NERSC), a U.S.~DOE Office of Science User Facility, operated under
Contract No.~DE-AC02-05CH11231 using NERSC awards DDR-ERCAP0034262,
ALCC-ERCAP0034775, ALCC-ERCAP0042347.

%% file: paper.bbl

\begin{thebibliography}{71}


\ifx \showCODEN    \undefined \def \showCODEN     #1{\unskip}     \fi
\ifx \showISBNx    \undefined \def \showISBNx     #1{\unskip}     \fi
\ifx \showISBNxiii \undefined \def \showISBNxiii  #1{\unskip}     \fi
\ifx \showISSN     \undefined \def \showISSN      #1{\unskip}     \fi
\ifx \showLCCN     \undefined \def \showLCCN      #1{\unskip}     \fi
\ifx \shownote     \undefined \def \shownote      #1{#1}          \fi
\ifx \showarticletitle \undefined \def \showarticletitle #1{#1}   \fi
\ifx \showURL      \undefined \def \showURL       {\relax}        \fi
\providecommand\bibfield[2]{#2}
\providecommand\bibinfo[2]{#2}
\providecommand\natexlab[1]{#1}
\providecommand\showeprint[2][]{arXiv:#2}

\bibitem[Alon and Yahav(2020)]%
        {alon2021bottleneck}
\bibfield{author}{\bibinfo{person}{Uri Alon} {and} \bibinfo{person}{Eran Yahav}.} \bibinfo{year}{2020}\natexlab{}.
\newblock \showarticletitle{On the bottleneck of graph neural networks and its practical implications}.
\newblock \bibinfo{journal}{\emph{arXiv preprint arXiv:2006.05205}}.
\newblock


\bibitem[Arnab et~al\mbox{.}(2021)]%
        {arnab2021vivit}
\bibfield{author}{\bibinfo{person}{Anurag Arnab}, \bibinfo{person}{Mostafa Dehghani}, \bibinfo{person}{Georg Heigold}, \bibinfo{person}{Chen Sun}, \bibinfo{person}{Mario Lu{\v{c}}i{\'c}}, {and} \bibinfo{person}{Cordelia Schmid}.} \bibinfo{year}{2021}\natexlab{}.
\newblock \showarticletitle{Vivit: A video vision transformer}. In \bibinfo{booktitle}{\emph{2021 IEEE/CVF international conference on computer vision (ICCV)}}. IEEE, \bibinfo{pages}{6816--6826}.
\newblock


\bibitem[Bechler-Speicher et~al\mbox{.}(2026)]%
        {graphbff2026}
\bibfield{author}{\bibinfo{person}{Maya Bechler-Speicher}, \bibinfo{person}{Yoel Gottlieb}, \bibinfo{person}{Andrey Isakov}, \bibinfo{person}{David Abensur}, \bibinfo{person}{Ami Tavory}, \bibinfo{person}{Daniel Haimovich}, \bibinfo{person}{Ido Guy}, {and} \bibinfo{person}{Udi Weinsberg}.} \bibinfo{year}{2026}\natexlab{}.
\newblock \bibinfo{title}{Billion-Scale Graph Foundation Models}.
\newblock
\showeprint[arxiv]{2602.04768}~[cs.LG]


\bibitem[Bharadwaj et~al\mbox{.}(2022)]%
        {bharadwaj2022distributed}
\bibfield{author}{\bibinfo{person}{Vivek Bharadwaj}, \bibinfo{person}{Ayd{\i}n Bulu{\c{c}}}, {and} \bibinfo{person}{James Demmel}.} \bibinfo{year}{2022}\natexlab{}.
\newblock \showarticletitle{Distributed-memory sparse kernels for machine learning}. In \bibinfo{booktitle}{\emph{2022 IEEE International Parallel and Distributed Processing Symposium (IPDPS)}}. IEEE, \bibinfo{pages}{47--58}.
\newblock


\bibitem[Broido and Clauset(2019)]%
        {broido2019scale}
\bibfield{author}{\bibinfo{person}{Anna~D Broido} {and} \bibinfo{person}{Aaron Clauset}.} \bibinfo{year}{2019}\natexlab{}.
\newblock \showarticletitle{Scale-free networks are rare}.
\newblock \bibinfo{journal}{\emph{Nature communications}} \bibinfo{volume}{10}, \bibinfo{number}{1} (\bibinfo{year}{2019}), \bibinfo{pages}{1017}.
\newblock


\bibitem[Buluc and Gilbert(2008)]%
        {buluc2008hypersparse}
\bibfield{author}{\bibinfo{person}{Aydin Buluc} {and} \bibinfo{person}{John~R Gilbert}.} \bibinfo{year}{2008}\natexlab{}.
\newblock \showarticletitle{On the representation and multiplication of hypersparse matrices}. In \bibinfo{booktitle}{\emph{2008 IEEE International Symposium on Parallel and Distributed Processing}}. IEEE, \bibinfo{pages}{1--11}.
\newblock


\bibitem[Cai et~al\mbox{.}(2021)]%
        {dgcl}
\bibfield{author}{\bibinfo{person}{Zhenkun Cai}, \bibinfo{person}{Xiao Yan}, \bibinfo{person}{Yidi Wu}, \bibinfo{person}{Kaihao Ma}, \bibinfo{person}{James Cheng}, {and} \bibinfo{person}{Fan Yu}.} \bibinfo{year}{2021}\natexlab{}.
\newblock \showarticletitle{DGCL: an efficient communication library for distributed GNN training}. In \bibinfo{booktitle}{\emph{Proceedings of the Sixteenth European Conference on Computer Systems}} (Online Event, United Kingdom) \emph{(\bibinfo{series}{EuroSys '21})}. \bibinfo{publisher}{Association for Computing Machinery}, \bibinfo{address}{New York, NY, USA}, \bibinfo{pages}{130–144}.
\newblock
\showISBNx{9781450383349}
\href{https://doi.org/10.1145/3447786.3456233}{doi:\nolinkurl{10.1145/3447786.3456233}}


\bibitem[Chen et~al\mbox{.}(2025)]%
        {chen2025mesh}
\bibfield{author}{\bibinfo{person}{Sirui Chen}, \bibinfo{person}{Jingji Chen}, \bibinfo{person}{Siqi Zhu}, \bibinfo{person}{Ziheng Jiang}, \bibinfo{person}{Yanghua Peng}, {and} \bibinfo{person}{Xuehai Qian}.} \bibinfo{year}{2025}\natexlab{}.
\newblock \bibinfo{title}{{Mesh-Attention}: A New Communication-Efficient Distributed Attention with Improved Data Locality}.
\newblock
\showeprint[arxiv]{2512.20968}~[cs.DC]


\bibitem[Dao(2024)]%
        {dao2024flashattention2}
\bibfield{author}{\bibinfo{person}{Tri Dao}.} \bibinfo{year}{2024}\natexlab{}.
\newblock \showarticletitle{Flashattention-2: Faster attention with better parallelism and work partitioning}. In \bibinfo{booktitle}{\emph{International Conference on Learning Representations}}, Vol.~\bibinfo{volume}{2024}. \bibinfo{pages}{35549--35562}.
\newblock


\bibitem[Dao et~al\mbox{.}(2022)]%
        {dao2022flashattention}
\bibfield{author}{\bibinfo{person}{Tri Dao}, \bibinfo{person}{Dan Fu}, \bibinfo{person}{Stefano Ermon}, \bibinfo{person}{Atri Rudra}, {and} \bibinfo{person}{Christopher R{\'e}}.} \bibinfo{year}{2022}\natexlab{}.
\newblock \showarticletitle{Flashattention: Fast and memory-efficient exact attention with io-awareness}.
\newblock \bibinfo{journal}{\emph{Advances in Neural Information Processing Systems}}  \bibinfo{volume}{35} (\bibinfo{year}{2022}), \bibinfo{pages}{16344--16359}.
\newblock


\bibitem[Dao et~al\mbox{.}(2023)]%
        {dao2023flashdecoding}
\bibfield{author}{\bibinfo{person}{Tri Dao}, \bibinfo{person}{Daniel Haziza}, \bibinfo{person}{Francisco Massa}, {and} \bibinfo{person}{Grigory Sizov}.} \bibinfo{year}{2023}\natexlab{}.
\newblock \bibinfo{title}{Flash-Decoding for Long-Context Inference}.
\newblock \bibinfo{howpublished}{\url{https://crfm.stanford.edu/2023/10/12/flashdecoding.html}}.
\newblock


\bibitem[De~Sensi et~al\mbox{.}(2020)]%
        {slingshot}
\bibfield{author}{\bibinfo{person}{Daniele De~Sensi}, \bibinfo{person}{Salvatore Di~Girolamo}, \bibinfo{person}{Kim~H McMahon}, \bibinfo{person}{Duncan Roweth}, {and} \bibinfo{person}{Torsten Hoefler}.} \bibinfo{year}{2020}\natexlab{}.
\newblock \showarticletitle{An in-depth analysis of the slingshot interconnect}. In \bibinfo{booktitle}{\emph{SC20: International Conference for High Performance Computing, Networking, Storage and Analysis}}. IEEE, \bibinfo{pages}{1--14}.
\newblock


\bibitem[Deng et~al\mbox{.}(2024)]%
        {deng2024polynormer}
\bibfield{author}{\bibinfo{person}{Chenhui Deng}, \bibinfo{person}{Zichao Yue}, {and} \bibinfo{person}{Zhiru Zhang}.} \bibinfo{year}{2024}\natexlab{}.
\newblock \showarticletitle{Polynormer: Polynomial-expressive graph transformer in linear time}. In \bibinfo{booktitle}{\emph{International Conference on Learning Representations}}, Vol.~\bibinfo{volume}{2024}. \bibinfo{pages}{18323--18348}.
\newblock


\bibitem[Dwivedi and Bresson(2020)]%
        {dwivedi2020gt}
\bibfield{author}{\bibinfo{person}{Vijay~Prakash Dwivedi} {and} \bibinfo{person}{Xavier Bresson}.} \bibinfo{year}{2020}\natexlab{}.
\newblock \showarticletitle{A generalization of transformer networks to graphs}.
\newblock \bibinfo{journal}{\emph{arXiv preprint arXiv:2012.09699}}.
\newblock


\bibitem[Dwivedi et~al\mbox{.}(2022)]%
        {dwivedi2022lrgb}
\bibfield{author}{\bibinfo{person}{Vijay~Prakash Dwivedi}, \bibinfo{person}{Ladislav Ramp{\'a}{\v{s}}ek}, \bibinfo{person}{Michael Galkin}, \bibinfo{person}{Ali Parviz}, \bibinfo{person}{Guy Wolf}, \bibinfo{person}{Anh~Tuan Luu}, {and} \bibinfo{person}{Dominique Beaini}.} \bibinfo{year}{2022}\natexlab{}.
\newblock \showarticletitle{Long range graph benchmark}.
\newblock \bibinfo{journal}{\emph{Advances in Neural Information Processing Systems}}  \bibinfo{volume}{35}, \bibinfo{pages}{22326--22340}.
\newblock


\bibitem[Fan et~al\mbox{.}(2019)]%
        {GNN-social-recommendation}
\bibfield{author}{\bibinfo{person}{Wenqi Fan}, \bibinfo{person}{Yao Ma}, \bibinfo{person}{Qing Li}, \bibinfo{person}{Yuan He}, \bibinfo{person}{Eric Zhao}, \bibinfo{person}{Jiliang Tang}, {and} \bibinfo{person}{Dawei Yin}.} \bibinfo{year}{2019}\natexlab{}.
\newblock \showarticletitle{Graph neural networks for social recommendation}. In \bibinfo{booktitle}{\emph{The world wide web conference}}. \bibinfo{pages}{417--426}.
\newblock
\urldef\tempurl%
\url{https://doi.org/10.1145/3308558.3313488}
\showURL{%
\tempurl}


\bibitem[Fang and Zhao(2024)]%
        {fang2024usp}
\bibfield{author}{\bibinfo{person}{Jiarui Fang} {and} \bibinfo{person}{Shangchun Zhao}.} \bibinfo{year}{2024}\natexlab{}.
\newblock \bibinfo{title}{{USP}: A Unified Sequence Parallelism Approach for Long Context Generative {AI}}.
\newblock
\showeprint[arxiv]{2405.07719}~[cs.LG]


\bibitem[Fey and Lenssen(2019)]%
        {pytorchgeometric}
\bibfield{author}{\bibinfo{person}{Matthias Fey} {and} \bibinfo{person}{Jan~Eric Lenssen}.} \bibinfo{year}{2019}\natexlab{}.
\newblock \bibinfo{title}{Fast Graph Representation Learning with PyTorch Geometric}.
\newblock
\showeprint[arxiv]{1903.02428}~[cs.LG]
\urldef\tempurl%
\url{https://arxiv.org/abs/1903.02428}
\showURL{%
\tempurl}


\bibitem[Gilmer et~al\mbox{.}(2017)]%
        {gilmer2017mpnn}
\bibfield{author}{\bibinfo{person}{Justin Gilmer}, \bibinfo{person}{Samuel~S Schoenholz}, \bibinfo{person}{Patrick~F Riley}, \bibinfo{person}{Oriol Vinyals}, {and} \bibinfo{person}{George~E Dahl}.} \bibinfo{year}{2017}\natexlab{}.
\newblock \showarticletitle{Neural message passing for quantum chemistry}. In \bibinfo{booktitle}{\emph{International conference on machine learning}}. Pmlr, \bibinfo{pages}{1263--1272}.
\newblock


\bibitem[Gu et~al\mbox{.}(2024)]%
        {gu2024loongtrain}
\bibfield{author}{\bibinfo{person}{Diandian Gu}, \bibinfo{person}{Peng Sun}, \bibinfo{person}{Qinghao Hu}, \bibinfo{person}{Ting Huang}, \bibinfo{person}{Xun Chen}, \bibinfo{person}{Yingtong Xiong}, \bibinfo{person}{Guoteng Wang}, \bibinfo{person}{Qiaoling Chen}, \bibinfo{person}{Shangchun Zhao}, \bibinfo{person}{Jiarui Fang}, \bibinfo{person}{Yonggang Wen}, \bibinfo{person}{Tianwei Zhang}, \bibinfo{person}{Xin Jin}, {and} \bibinfo{person}{Xuanzhe Liu}.} \bibinfo{year}{2024}\natexlab{}.
\newblock \bibinfo{title}{{LoongTrain}: Efficient Training of Long-Sequence {LLMs} with Head-Context Parallelism}.
\newblock
\showeprint[arxiv]{2406.18485}~[cs.DC]


\bibitem[Hamilton et~al\mbox{.}(2018)]%
        {graphsage}
\bibfield{author}{\bibinfo{person}{William~L. Hamilton}, \bibinfo{person}{Rex Ying}, {and} \bibinfo{person}{Jure Leskovec}.} \bibinfo{year}{2018}\natexlab{}.
\newblock \bibinfo{title}{Inductive Representation Learning on Large Graphs}.
\newblock
\showeprint[arxiv]{1706.02216}~[cs.SI]
\urldef\tempurl%
\url{https://doi.org/10.48550/arXiv.1706.02216}
\showURL{%
\tempurl}


\bibitem[Hockney(1994)]%
        {hockney1994communication}
\bibfield{author}{\bibinfo{person}{Roger~W. Hockney}.} \bibinfo{year}{1994}\natexlab{}.
\newblock \showarticletitle{The communication challenge for MPP: Intel Paragon and Meiko CS-2}.
\newblock \bibinfo{journal}{\emph{Parallel Comput.}} \bibinfo{volume}{20}, \bibinfo{number}{3} (\bibinfo{date}{March} \bibinfo{year}{1994}), \bibinfo{pages}{389–398}.
\newblock
\showISSN{0167-8191}
\href{https://doi.org/10.1016/S0167-8191(06)80021-9}{doi:\nolinkurl{10.1016/S0167-8191(06)80021-9}}


\bibitem[Hu et~al\mbox{.}(2021)]%
        {ogb}
\bibfield{author}{\bibinfo{person}{Weihua Hu}, \bibinfo{person}{Matthias Fey}, \bibinfo{person}{Marinka Zitnik}, \bibinfo{person}{Yuxiao Dong}, \bibinfo{person}{Hongyu Ren}, \bibinfo{person}{Bowen Liu}, \bibinfo{person}{Michele Catasta}, {and} \bibinfo{person}{Jure Leskovec}.} \bibinfo{year}{2021}\natexlab{}.
\newblock \bibinfo{title}{Open Graph Benchmark: Datasets for Machine Learning on Graphs}.
\newblock
\showeprint[arxiv]{2005.00687}~[cs.LG]
\urldef\tempurl%
\url{https://doi.org/10.48550/arXiv.2005.00687}
\showURL{%
\tempurl}


\bibitem[Isaev et~al\mbox{.}(2023)]%
        {isaevsc23}
\bibfield{author}{\bibinfo{person}{Mikhail Isaev}, \bibinfo{person}{Nic Mcdonald}, \bibinfo{person}{Larry Dennison}, {and} \bibinfo{person}{Richard Vuduc}.} \bibinfo{year}{2023}\natexlab{}.
\newblock \showarticletitle{Calculon: a methodology and tool for high-level co-design of systems and large language models}. In \bibinfo{booktitle}{\emph{Proceedings of the International Conference for High Performance Computing, Networking, Storage and Analysis}} (Denver, CO, USA) \emph{(\bibinfo{series}{SC '23})}. \bibinfo{publisher}{Association for Computing Machinery}, \bibinfo{address}{New York, NY, USA}, Article \bibinfo{articleno}{71}, \bibinfo{numpages}{14}~pages.
\newblock
\showISBNx{9798400701092}
\href{https://doi.org/10.1145/3581784.3607102}{doi:\nolinkurl{10.1145/3581784.3607102}}


\bibitem[Jacobs et~al\mbox{.}(2023)]%
        {jacobs2023ulysses}
\bibfield{author}{\bibinfo{person}{Sam~Ade Jacobs}, \bibinfo{person}{Masahiro Tanaka}, \bibinfo{person}{Chengming Zhang}, \bibinfo{person}{Minjia Zhang}, \bibinfo{person}{Shuaiwen~Leon Song}, \bibinfo{person}{Samyam Rajbhandari}, {and} \bibinfo{person}{Yuxiong He}.} \bibinfo{year}{2023}\natexlab{}.
\newblock \bibinfo{title}{{DeepSpeed Ulysses}: System Optimizations for Enabling Training of Extreme Long Sequence Transformer Models}.
\newblock
\showeprint[arxiv]{2309.14509}~[cs.LG]


\bibitem[Jia et~al\mbox{.}(2020)]%
        {roc-gnn}
\bibfield{author}{\bibinfo{person}{Zhihao Jia}, \bibinfo{person}{Sina Lin}, \bibinfo{person}{Mingyu Gao}, \bibinfo{person}{Matei Zaharia}, {and} \bibinfo{person}{Alex Aiken}.} \bibinfo{year}{2020}\natexlab{}.
\newblock \showarticletitle{Improving the accuracy, scalability, and performance of graph neural networks with roc}.
\newblock \bibinfo{journal}{\emph{Proceedings of Machine Learning and Systems}}  \bibinfo{volume}{2} (\bibinfo{year}{2020}), \bibinfo{pages}{187--198}.
\newblock


\bibitem[Karypis and Kumar(1998)]%
        {metis}
\bibfield{author}{\bibinfo{person}{George Karypis} {and} \bibinfo{person}{Vipin Kumar}.} \bibinfo{year}{1998}\natexlab{}.
\newblock \showarticletitle{A fast and high quality multilevel scheme for partitioning irregular graphs}.
\newblock \bibinfo{journal}{\emph{SIAM Journal on scientific Computing}} \bibinfo{volume}{20}, \bibinfo{number}{1} (\bibinfo{year}{1998}), \bibinfo{pages}{359--392}.
\newblock


\bibitem[Kipf and Welling(2016)]%
        {KipfW16}
\bibfield{author}{\bibinfo{person}{Thomas~N. Kipf} {and} \bibinfo{person}{Max Welling}.} \bibinfo{year}{2016}\natexlab{}.
\newblock \showarticletitle{Semi-Supervised Classification with Graph Convolutional Networks}.
\newblock \bibinfo{journal}{\emph{CoRR}}  \bibinfo{volume}{abs/1609.02907} (\bibinfo{year}{2016}).
\newblock
\showeprint{1609.02907}
\urldef\tempurl%
\url{https://doi.org/10.48550/arXiv.1609.02907}
\showURL{%
\tempurl}


\bibitem[Korthikanti et~al\mbox{.}(2023)]%
        {korthikanti2023sp}
\bibfield{author}{\bibinfo{person}{Vijay~Anand Korthikanti}, \bibinfo{person}{Jared Casper}, \bibinfo{person}{Sangkug Lym}, \bibinfo{person}{Lawrence McAfee}, \bibinfo{person}{Michael Andersch}, \bibinfo{person}{Mohammad Shoeybi}, {and} \bibinfo{person}{Bryan Catanzaro}.} \bibinfo{year}{2023}\natexlab{}.
\newblock \showarticletitle{Reducing activation recomputation in large transformer models}.
\newblock \bibinfo{journal}{\emph{Proceedings of Machine Learning and Systems}}  \bibinfo{volume}{5}, \bibinfo{pages}{341--353}.
\newblock


\bibitem[Kreuzer et~al\mbox{.}(2021)]%
        {kreuzer2021san}
\bibfield{author}{\bibinfo{person}{Devin Kreuzer}, \bibinfo{person}{Dominique Beaini}, \bibinfo{person}{Will Hamilton}, \bibinfo{person}{Vincent L{\'e}tourneau}, {and} \bibinfo{person}{Prudencio Tossou}.} \bibinfo{year}{2021}\natexlab{}.
\newblock \showarticletitle{Rethinking graph transformers with spectral attention}.
\newblock \bibinfo{journal}{\emph{Advances in neural information processing systems}}  \bibinfo{volume}{34}, \bibinfo{pages}{21618--21629}.
\newblock


\bibitem[Li et~al\mbox{.}(2018)]%
        {deeper-insights-gnn}
\bibfield{author}{\bibinfo{person}{Qimai Li}, \bibinfo{person}{Zhichao Han}, {and} \bibinfo{person}{Xiao-Ming Wu}.} \bibinfo{year}{2018}\natexlab{}.
\newblock \showarticletitle{Deeper insights into graph convolutional networks for semi-supervised learning}. In \bibinfo{booktitle}{\emph{Proceedings of the Thirty-Second AAAI Conference on Artificial Intelligence and Thirtieth Innovative Applications of Artificial Intelligence Conference and Eighth AAAI Symposium on Educational Advances in Artificial Intelligence}} (New Orleans, Louisiana, USA) \emph{(\bibinfo{series}{AAAI'18/IAAI'18/EAAI'18})}. \bibinfo{publisher}{AAAI Press}, Article \bibinfo{articleno}{433}, \bibinfo{numpages}{8}~pages.
\newblock
\showISBNx{978-1-57735-800-8}
\urldef\tempurl%
\url{https://doi.org/10.1609/aaai.v32i1.11604}
\showURL{%
\tempurl}


\bibitem[Li and Chandramowlishwaran(2025)]%
        {li2025fused3s}
\bibfield{author}{\bibinfo{person}{Zitong Li} {and} \bibinfo{person}{Aparna Chandramowlishwaran}.} \bibinfo{year}{2025}\natexlab{}.
\newblock \showarticletitle{Fused3S: Fast Sparse Attention on Tensor Cores}. In \bibinfo{booktitle}{\emph{Proceedings of the 39th ACM International Conference on Supercomputing}}. \bibinfo{pages}{104--118}.
\newblock


\bibitem[Liao and Smidt(2022)]%
        {liao2023equiformer}
\bibfield{author}{\bibinfo{person}{Yi-Lun Liao} {and} \bibinfo{person}{Tess Smidt}.} \bibinfo{year}{2022}\natexlab{}.
\newblock \showarticletitle{Equiformer: Equivariant graph attention transformer for 3d atomistic graphs}.
\newblock \bibinfo{journal}{\emph{arXiv preprint arXiv:2206.11990}}.
\newblock


\bibitem[Lin et~al\mbox{.}(2026)]%
        {lin2026dac}
\bibfield{author}{\bibinfo{person}{Jun-Liang Lin}, \bibinfo{person}{Kamesh Madduri}, {and} \bibinfo{person}{Mahmut~Taylan Kandemir}.} \bibinfo{year}{2026}\natexlab{}.
\newblock \showarticletitle{Scalable and Adaptive Parallel Training of Graph Transformer on Large Graphs}. In \bibinfo{booktitle}{\emph{Proceedings of the 63rd ACM/IEEE Design Automation Conference}} (Long Beach, CA, USA) \emph{(\bibinfo{series}{DAC '26})}. \bibinfo{publisher}{Association for Computing Machinery}, \bibinfo{address}{New York, NY, USA}, Article \bibinfo{articleno}{252}, \bibinfo{numpages}{7}~pages.
\newblock
\showISBNx{9798400722547}
\href{https://doi.org/10.1145/3770743.3804417}{doi:\nolinkurl{10.1145/3770743.3804417}}


\bibitem[Liu et~al\mbox{.}(2025)]%
        {deepseek2025v32}
\bibfield{author}{\bibinfo{person}{Aixin Liu}, \bibinfo{person}{Aoxue Mei}, \bibinfo{person}{Bangcai Lin}, \bibinfo{person}{Bing Xue}, \bibinfo{person}{Bingxuan Wang}, \bibinfo{person}{Bingzheng Xu}, \bibinfo{person}{Bochao Wu}, \bibinfo{person}{Bowei Zhang}, \bibinfo{person}{Chaofan Lin}, \bibinfo{person}{Chen Dong}, {et~al\mbox{.}}} \bibinfo{year}{2025}\natexlab{}.
\newblock \bibinfo{title}{{DeepSeek-V3.2}: Pushing the Frontier of Open Large Language Models}.
\newblock
\showeprint[arxiv]{2512.02556}~[cs.CL]


\bibitem[Liu et~al\mbox{.}(2023)]%
        {liu2023ring}
\bibfield{author}{\bibinfo{person}{Hao Liu}, \bibinfo{person}{Matei Zaharia}, {and} \bibinfo{person}{Pieter Abbeel}.} \bibinfo{year}{2023}\natexlab{}.
\newblock \bibinfo{title}{Ring Attention with Blockwise Transformers for Near-Infinite Context}.
\newblock
\showeprint[arxiv]{2310.01889}~[cs.CL]


\bibitem[Liu et~al\mbox{.}(2024)]%
        {liu2024dfgnn}
\bibfield{author}{\bibinfo{person}{Jiahui Liu}, \bibinfo{person}{Zhenkun Cai}, \bibinfo{person}{Zhiyong Chen}, {and} \bibinfo{person}{Minjie Wang}.} \bibinfo{year}{2024}\natexlab{}.
\newblock \showarticletitle{Df-gnn: Dynamic fusion framework for attention graph neural networks on gpus}.
\newblock \bibinfo{journal}{\emph{arXiv preprint arXiv:2411.16127}}.
\newblock


\bibitem[Md et~al\mbox{.}(2021)]%
        {md2021distgnn}
\bibfield{author}{\bibinfo{person}{Vasimuddin Md}, \bibinfo{person}{Sanchit Misra}, \bibinfo{person}{Guixiang Ma}, \bibinfo{person}{Ramanarayan Mohanty}, \bibinfo{person}{Evangelos Georganas}, \bibinfo{person}{Alexander Heinecke}, \bibinfo{person}{Dhiraj Kalamkar}, \bibinfo{person}{Nesreen~K Ahmed}, {and} \bibinfo{person}{Sasikanth Avancha}.} \bibinfo{year}{2021}\natexlab{}.
\newblock \showarticletitle{Distgnn: Scalable distributed training for large-scale graph neural networks}. In \bibinfo{booktitle}{\emph{Proceedings of the International Conference for High Performance Computing, Networking, Storage and Analysis}}. \bibinfo{pages}{1--14}.
\newblock


\bibitem[Merrill and Garland(2016)]%
        {merrill2016merge}
\bibfield{author}{\bibinfo{person}{Duane Merrill} {and} \bibinfo{person}{Michael Garland}.} \bibinfo{year}{2016}\natexlab{}.
\newblock \showarticletitle{Merge-based parallel sparse matrix-vector multiplication}. In \bibinfo{booktitle}{\emph{SC'16: Proceedings of the International Conference for High Performance Computing, Networking, Storage and Analysis}}. IEEE, \bibinfo{pages}{678--689}.
\newblock


\bibitem[Mitzenmacher(2004)]%
        {mitzenmacher2004brief}
\bibfield{author}{\bibinfo{person}{Michael Mitzenmacher}.} \bibinfo{year}{2004}\natexlab{}.
\newblock \showarticletitle{A brief history of generative models for power law and lognormal distributions}.
\newblock \bibinfo{journal}{\emph{Internet mathematics}} \bibinfo{volume}{1}, \bibinfo{number}{2} (\bibinfo{year}{2004}), \bibinfo{pages}{226--251}.
\newblock


\bibitem[Mostafa(2022)]%
        {mostafa2022sar}
\bibfield{author}{\bibinfo{person}{Hesham Mostafa}.} \bibinfo{year}{2022}\natexlab{}.
\newblock \showarticletitle{Sequential aggregation and rematerialization: Distributed full-batch training of graph neural networks on large graphs}.
\newblock \bibinfo{journal}{\emph{Proceedings of Machine Learning and Systems}}  \bibinfo{volume}{4} (\bibinfo{year}{2022}), \bibinfo{pages}{265--275}.
\newblock


\bibitem[Mukhopadhyay et~al\mbox{.}(2024)]%
        {cagnet-sparsity-aware}
\bibfield{author}{\bibinfo{person}{Ujjaini Mukhopadhyay}, \bibinfo{person}{Alok Tripathy}, \bibinfo{person}{Oguz Selvitopi}, \bibinfo{person}{Katherine Yelick}, {and} \bibinfo{person}{Aydin Buluc}.} \bibinfo{year}{2024}\natexlab{}.
\newblock \showarticletitle{Sparsity-Aware Communication for Distributed Graph Neural Network Training}. In \bibinfo{booktitle}{\emph{Proceedings of the 53rd International Conference on Parallel Processing}} (Gotland, Sweden) \emph{(\bibinfo{series}{ICPP '24})}. \bibinfo{publisher}{Association for Computing Machinery}, \bibinfo{address}{New York, NY, USA}, \bibinfo{pages}{117–126}.
\newblock
\showISBNx{9798400717932}
\href{https://doi.org/10.1145/3673038.3673152}{doi:\nolinkurl{10.1145/3673038.3673152}}


\bibitem[Narayanan et~al\mbox{.}(2021)]%
        {megatronlm-2}
\bibfield{author}{\bibinfo{person}{Deepak Narayanan}, \bibinfo{person}{Mohammad Shoeybi}, \bibinfo{person}{Jared Casper}, \bibinfo{person}{Patrick LeGresley}, \bibinfo{person}{Mostofa Patwary}, \bibinfo{person}{Vijay Korthikanti}, \bibinfo{person}{Dmitri Vainbrand}, \bibinfo{person}{Prethvi Kashinkunti}, \bibinfo{person}{Julie Bernauer}, \bibinfo{person}{Bryan Catanzaro}, \bibinfo{person}{Amar Phanishayee}, {and} \bibinfo{person}{Matei Zaharia}.} \bibinfo{year}{2021}\natexlab{}.
\newblock \showarticletitle{Efficient Large-Scale Language Model Training on {GPU} Clusters}.
\newblock \bibinfo{journal}{\emph{CoRR}}  \bibinfo{volume}{abs/2104.04473} (\bibinfo{year}{2021}).
\newblock
\showeprint[arxiv]{2104.04473}


\bibitem[NERSC({[n.\,d.]})]%
        {perlmutter}
\bibfield{author}{\bibinfo{person}{NERSC}.} \bibinfo{year}{[n.\,d.]}\natexlab{}.
\newblock \bibinfo{title}{Perlmutter System Architecture}.
\newblock \bibinfo{howpublished}{\url{https://docs.nersc.gov/systems/perlmutter/architecture/}}.
\newblock


\bibitem[NVIDIA(2017)]%
        {nccl-tests}
\bibfield{author}{\bibinfo{person}{NVIDIA}.} \bibinfo{year}{2017}\natexlab{}.
\newblock \bibinfo{title}{NCCL Tests}.
\newblock \bibinfo{howpublished}{\url{https://github.com/NVIDIA/nccl-tests}}.
\newblock


\bibitem[Pang et~al\mbox{.}(2024)]%
        {pang2024rode}
\bibfield{author}{\bibinfo{person}{Meng Pang}, \bibinfo{person}{Xiang Fei}, \bibinfo{person}{Peng Qu}, \bibinfo{person}{Youhui Zhang}, {and} \bibinfo{person}{Zhaolin Li}.} \bibinfo{year}{2024}\natexlab{}.
\newblock \showarticletitle{A row decomposition-based approach for sparse matrix multiplication on GPUs}. In \bibinfo{booktitle}{\emph{Proceedings of the 29th ACM SIGPLAN Annual Symposium on Principles and Practice of Parallel Programming}}. \bibinfo{pages}{377--389}.
\newblock


\bibitem[Paszke et~al\mbox{.}(2019)]%
        {paszke2019pytorch}
\bibfield{author}{\bibinfo{person}{Adam Paszke}, \bibinfo{person}{Sam Gross}, \bibinfo{person}{Francisco Massa}, \bibinfo{person}{Adam Lerer}, \bibinfo{person}{James Bradbury}, \bibinfo{person}{Gregory Chanan}, \bibinfo{person}{Trevor Killeen}, \bibinfo{person}{Zeming Lin}, \bibinfo{person}{Natalia Gimelshein}, \bibinfo{person}{Luca Antiga}, \bibinfo{person}{Alban Desmaison}, \bibinfo{person}{Andreas Kopf}, \bibinfo{person}{Edward Yang}, \bibinfo{person}{Zachary DeVito}, \bibinfo{person}{Martin Raison}, \bibinfo{person}{Alykhan Tejani}, \bibinfo{person}{Sasank Chilamkurthy}, \bibinfo{person}{Benoit Steiner}, \bibinfo{person}{Lu Fang}, \bibinfo{person}{Junjie Bai}, {and} \bibinfo{person}{Soumith Chintala}.} \bibinfo{year}{2019}\natexlab{}.
\newblock \showarticletitle{PyTorch: An Imperative Style, High-Performance Deep Learning Library}. In \bibinfo{booktitle}{\emph{Advances in Neural Information Processing Systems}}, \bibfield{editor}{\bibinfo{person}{H.~Wallach}, \bibinfo{person}{H.~Larochelle}, \bibinfo{person}{A.~Beygelzimer}, \bibinfo{person}{F.~d\textquotesingle Alch\'{e}-Buc}, \bibinfo{person}{E.~Fox}, {and} \bibinfo{person}{R.~Garnett}} (Eds.), Vol.~\bibinfo{volume}{32}. \bibinfo{publisher}{Curran Associates, Inc.}
\newblock
\urldef\tempurl%
\url{https://proceedings.neurips.cc/paper/2019/file/bdbca288fee7f92f2bfa9f7012727740-Paper.pdf}
\showURL{%
\tempurl}


\bibitem[Peng et~al\mbox{.}(2022)]%
        {sancus}
\bibfield{author}{\bibinfo{person}{Jingshu Peng}, \bibinfo{person}{Zhao Chen}, \bibinfo{person}{Yingxia Shao}, \bibinfo{person}{Yanyan Shen}, \bibinfo{person}{Lei Chen}, {and} \bibinfo{person}{Jiannong Cao}.} \bibinfo{year}{2022}\natexlab{}.
\newblock \showarticletitle{Sancus: staleness-aware communication-avoiding full-graph decentralized training in large-scale graph neural networks}.
\newblock \bibinfo{journal}{\emph{Proc. VLDB Endow.}} \bibinfo{volume}{15}, \bibinfo{number}{9} (\bibinfo{date}{May} \bibinfo{year}{2022}), \bibinfo{pages}{1937–1950}.
\newblock
\showISSN{2150-8097}
\href{https://doi.org/10.14778/3538598.3538614}{doi:\nolinkurl{10.14778/3538598.3538614}}


\bibitem[Price et~al\mbox{.}(2025)]%
        {price2025gencast}
\bibfield{author}{\bibinfo{person}{Ilan Price}, \bibinfo{person}{Alvaro Sanchez-Gonzalez}, \bibinfo{person}{Ferran Alet}, \bibinfo{person}{Tom~R. Andersson}, \bibinfo{person}{Andrew El-Kadi}, \bibinfo{person}{Dominic Masters}, \bibinfo{person}{Timo Ewalds}, \bibinfo{person}{Jacklynn Stott}, \bibinfo{person}{Shakir Mohamed}, \bibinfo{person}{Peter Battaglia}, \bibinfo{person}{Remi Lam}, {and} \bibinfo{person}{Matthew Willson}.} \bibinfo{year}{2025}\natexlab{}.
\newblock \showarticletitle{Probabilistic weather forecasting with machine learning}.
\newblock \bibinfo{journal}{\emph{Nature}}  \bibinfo{volume}{637} (\bibinfo{year}{2025}), \bibinfo{pages}{84--90}.
\newblock


\bibitem[Rabenseifner(2004)]%
        {rabenseifneroptimization2004}
\bibfield{author}{\bibinfo{person}{Rolf Rabenseifner}.} \bibinfo{year}{2004}\natexlab{}.
\newblock \showarticletitle{Optimization of Collective Reduction Operations}. In \bibinfo{booktitle}{\emph{Computational Science - ICCS 2004}}, \bibfield{editor}{\bibinfo{person}{Marian Bubak}, \bibinfo{person}{Geert~Dick van Albada}, \bibinfo{person}{Peter M.~A. Sloot}, {and} \bibinfo{person}{Jack Dongarra}} (Eds.). \bibinfo{publisher}{Springer Berlin Heidelberg}, \bibinfo{address}{Berlin, Heidelberg}, \bibinfo{pages}{1--9}.
\newblock
\showISBNx{978-3-540-24685-5}


\bibitem[Rahman et~al\mbox{.}(2021)]%
        {rahman2021fusedmm}
\bibfield{author}{\bibinfo{person}{Md~Khaledur Rahman}, \bibinfo{person}{Majedul~Haque Sujon}, {and} \bibinfo{person}{Ariful Azad}.} \bibinfo{year}{2021}\natexlab{}.
\newblock \showarticletitle{{FusedMM}: A Unified {SDDMM-SpMM} Kernel for Graph Embedding and Graph Neural Networks}. In \bibinfo{booktitle}{\emph{2021 IEEE International Parallel and Distributed Processing Symposium (IPDPS)}}. IEEE, \bibinfo{pages}{256--266}.
\newblock


\bibitem[Ramp{\'a}{\v{s}}ek et~al\mbox{.}(2022)]%
        {rampasek2022gps}
\bibfield{author}{\bibinfo{person}{Ladislav Ramp{\'a}{\v{s}}ek}, \bibinfo{person}{Michael Galkin}, \bibinfo{person}{Vijay~Prakash Dwivedi}, \bibinfo{person}{Anh~Tuan Luu}, \bibinfo{person}{Guy Wolf}, {and} \bibinfo{person}{Dominique Beaini}.} \bibinfo{year}{2022}\natexlab{}.
\newblock \showarticletitle{Recipe for a general, powerful, scalable graph transformer}.
\newblock \bibinfo{journal}{\emph{Advances in neural information processing systems}}  \bibinfo{volume}{35}, \bibinfo{pages}{14501--14515}.
\newblock


\bibitem[Ranjan et~al\mbox{.}(2025)]%
        {ranjan:sc2025}
\bibfield{author}{\bibinfo{person}{Aditya~K. Ranjan}, \bibinfo{person}{Siddharth Singh}, \bibinfo{person}{Cunyang Wei}, {and} \bibinfo{person}{Abhinav Bhatele}.} \bibinfo{year}{2025}\natexlab{}.
\newblock \showarticletitle{Plexus: Taming Billion-edge Graphs with {3D} Parallel Full-graph {GNN} Training}. In \bibinfo{booktitle}{\emph{Proceedings of the ACM/IEEE International Conference for High Performance Computing, Networking, Storage and Analysis}} \emph{(\bibinfo{series}{SC '25})}. \bibinfo{publisher}{ACM}.
\newblock
\urldef\tempurl%
\url{https://doi.acm.org/10.1145/3712285.3759890}
\showURL{%
\tempurl}


\bibitem[Scarselli et~al\mbox{.}(2008)]%
        {GNN-model}
\bibfield{author}{\bibinfo{person}{Franco Scarselli}, \bibinfo{person}{Marco Gori}, \bibinfo{person}{Ah~Chung Tsoi}, \bibinfo{person}{Markus Hagenbuchner}, {and} \bibinfo{person}{Gabriele Monfardini}.} \bibinfo{year}{2008}\natexlab{}.
\newblock \showarticletitle{The graph neural network model}.
\newblock \bibinfo{journal}{\emph{IEEE transactions on neural networks}} \bibinfo{volume}{20}, \bibinfo{number}{1} (\bibinfo{year}{2008}), \bibinfo{pages}{61--80}.
\newblock
\urldef\tempurl%
\url{https://doi.org/10.1109/TNN.2008.2005605}
\showURL{%
\tempurl}


\bibitem[Schlichtkrull et~al\mbox{.}(2018)]%
        {schlichtkrull2018rgcn}
\bibfield{author}{\bibinfo{person}{Michael Schlichtkrull}, \bibinfo{person}{Thomas~N Kipf}, \bibinfo{person}{Peter Bloem}, \bibinfo{person}{Rianne Van Den~Berg}, \bibinfo{person}{Ivan Titov}, {and} \bibinfo{person}{Max Welling}.} \bibinfo{year}{2018}\natexlab{}.
\newblock \showarticletitle{Modeling relational data with graph convolutional networks}. In \bibinfo{booktitle}{\emph{European semantic web conference}}. Springer, \bibinfo{pages}{593--607}.
\newblock


\bibitem[Shchur et~al\mbox{.}(2018)]%
        {shchur2018pitfalls}
\bibfield{author}{\bibinfo{person}{Oleksandr Shchur}, \bibinfo{person}{Maximilian Mumme}, \bibinfo{person}{Aleksandar Bojchevski}, {and} \bibinfo{person}{Stephan G{\"u}nnemann}.} \bibinfo{year}{2018}\natexlab{}.
\newblock \showarticletitle{Pitfalls of graph neural network evaluation}.
\newblock \bibinfo{journal}{\emph{arXiv preprint arXiv:1811.05868}}.
\newblock


\bibitem[Shi et~al\mbox{.}(2020)]%
        {shi2021unimp}
\bibfield{author}{\bibinfo{person}{Yunsheng Shi}, \bibinfo{person}{Zhengjie Huang}, \bibinfo{person}{Shikun Feng}, \bibinfo{person}{Hui Zhong}, \bibinfo{person}{Wenjin Wang}, {and} \bibinfo{person}{Yu Sun}.} \bibinfo{year}{2020}\natexlab{}.
\newblock \showarticletitle{Masked label prediction: Unified message passing model for semi-supervised classification}.
\newblock \bibinfo{journal}{\emph{arXiv preprint arXiv:2009.03509}}.
\newblock


\bibitem[Shirzad et~al\mbox{.}(2024)]%
        {shirzad2024spexphormer}
\bibfield{author}{\bibinfo{person}{Hamed Shirzad}, \bibinfo{person}{Honghao Lin}, \bibinfo{person}{Balaji Venkatachalam}, \bibinfo{person}{Ameya Velingker}, \bibinfo{person}{David Woodruff}, {and} \bibinfo{person}{Danica~J Sutherland}.} \bibinfo{year}{2024}\natexlab{}.
\newblock \showarticletitle{Even sparser graph transformers}.
\newblock \bibinfo{journal}{\emph{Advances in Neural Information Processing Systems}}  \bibinfo{volume}{37}, \bibinfo{pages}{71277--71305}.
\newblock


\bibitem[Shirzad et~al\mbox{.}(2023)]%
        {shirzad2023exphormer}
\bibfield{author}{\bibinfo{person}{Hamed Shirzad}, \bibinfo{person}{Ameya Velingker}, \bibinfo{person}{Balaji Venkatachalam}, \bibinfo{person}{Danica~J Sutherland}, {and} \bibinfo{person}{Ali~Kemal Sinop}.} \bibinfo{year}{2023}\natexlab{}.
\newblock \showarticletitle{Exphormer: Sparse transformers for graphs}. In \bibinfo{booktitle}{\emph{International conference on machine learning}}. PMLR, \bibinfo{pages}{31613--31632}.
\newblock


\bibitem[Singh et~al\mbox{.}(2024)]%
        {singh:sc2024}
\bibfield{author}{\bibinfo{person}{Siddharth Singh}, \bibinfo{person}{Prajwal Singhania}, \bibinfo{person}{Aditya Ranjan}, \bibinfo{person}{John Kirchenbauer}, \bibinfo{person}{Jonas Geiping}, \bibinfo{person}{Yuxin Wen}, \bibinfo{person}{Neel Jain}, \bibinfo{person}{Abhimanyu Hans}, \bibinfo{person}{Manli Shu}, \bibinfo{person}{Aditya Tomar}, \bibinfo{person}{Tom Goldstein}, {and} \bibinfo{person}{Abhinav Bhatele}.} \bibinfo{year}{2024}\natexlab{}.
\newblock \showarticletitle{Democratizing {AI}: Open-source Scalable {LLM} Training on {GPU}-based Supercomputers}. In \bibinfo{booktitle}{\emph{Proceedings of the ACM/IEEE International Conference for High Performance Computing, Networking, Storage and Analysis}} \emph{(\bibinfo{series}{SC '24})}.
\newblock
\urldef\tempurl%
\url{https://doi.org/10.1109/SC41406.2024.00010}
\showURL{%
\tempurl}


\bibitem[Thakur and Gropp(2003)]%
        {thakurimproving2003}
\bibfield{author}{\bibinfo{person}{Rajeev Thakur} {and} \bibinfo{person}{William~D. Gropp}.} \bibinfo{year}{2003}\natexlab{}.
\newblock \showarticletitle{Improving the Performance of Collective Operations in MPICH}. In \bibinfo{booktitle}{\emph{Recent Advances in Parallel Virtual Machine and Message Passing Interface}}, \bibfield{editor}{\bibinfo{person}{Jack Dongarra}, \bibinfo{person}{Domenico Laforenza}, {and} \bibinfo{person}{Salvatore Orlando}} (Eds.). \bibinfo{publisher}{Springer Berlin Heidelberg}, \bibinfo{address}{Berlin, Heidelberg}, \bibinfo{pages}{257--267}.
\newblock
\showISBNx{978-3-540-39924-7}


\bibitem[Tillet et~al\mbox{.}(2019)]%
        {tillet2019triton}
\bibfield{author}{\bibinfo{person}{Philippe Tillet}, \bibinfo{person}{Hsiang-Tsung Kung}, {and} \bibinfo{person}{David Cox}.} \bibinfo{year}{2019}\natexlab{}.
\newblock \showarticletitle{Triton: an intermediate language and compiler for tiled neural network computations}. In \bibinfo{booktitle}{\emph{Proceedings of the 3rd ACM SIGPLAN International Workshop on Machine Learning and Programming Languages}}. \bibinfo{pages}{10--19}.
\newblock


\bibitem[Tripathy et~al\mbox{.}(2020)]%
        {cagnet}
\bibfield{author}{\bibinfo{person}{Alok Tripathy}, \bibinfo{person}{Katherine Yelick}, {and} \bibinfo{person}{Ayd\i{}n Bulu\c{c}}.} \bibinfo{year}{2020}\natexlab{}.
\newblock \showarticletitle{Reducing communication in graph neural network training}. In \bibinfo{booktitle}{\emph{Proceedings of the International Conference for High Performance Computing, Networking, Storage and Analysis}} (Atlanta, Georgia) \emph{(\bibinfo{series}{SC '20})}. \bibinfo{publisher}{IEEE Press}, Article \bibinfo{articleno}{70}, \bibinfo{numpages}{17}~pages.
\newblock
\showISBNx{9781728199986}
\urldef\tempurl%
\url{https://doi.org/10.1109/SC41405.2020.00074}
\showURL{%
\tempurl}


\bibitem[Vaswani et~al\mbox{.}(2017)]%
        {vaswani2017attention}
\bibfield{author}{\bibinfo{person}{Ashish Vaswani}, \bibinfo{person}{Noam Shazeer}, \bibinfo{person}{Niki Parmar}, \bibinfo{person}{Jakob Uszkoreit}, \bibinfo{person}{Llion Jones}, \bibinfo{person}{Aidan~N Gomez}, \bibinfo{person}{{\L}ukasz Kaiser}, {and} \bibinfo{person}{Illia Polosukhin}.} \bibinfo{year}{2017}\natexlab{}.
\newblock \showarticletitle{Attention is all you need}. In \bibinfo{booktitle}{\emph{Advances in neural information processing systems}}. \bibinfo{pages}{5998--6008}.
\newblock


\bibitem[Veličković et~al\mbox{.}(2018)]%
        {GAT}
\bibfield{author}{\bibinfo{person}{Petar Veličković}, \bibinfo{person}{Guillem Cucurull}, \bibinfo{person}{Arantxa Casanova}, \bibinfo{person}{Adriana Romero}, \bibinfo{person}{Pietro Liò}, {and} \bibinfo{person}{Yoshua Bengio}.} \bibinfo{year}{2018}\natexlab{}.
\newblock \bibinfo{title}{Graph Attention Networks}.
\newblock
\showeprint[arxiv]{1710.10903}~[stat.ML]
\urldef\tempurl%
\url{https://arxiv.org/abs/1710.10903}
\showURL{%
\tempurl}


\bibitem[Wan et~al\mbox{.}(2022a)]%
        {bns-gcn}
\bibfield{author}{\bibinfo{person}{Cheng Wan}, \bibinfo{person}{Youjie Li}, \bibinfo{person}{Ang Li}, \bibinfo{person}{Nam~Sung Kim}, {and} \bibinfo{person}{Yingyan Lin}.} \bibinfo{year}{2022}\natexlab{a}.
\newblock \bibinfo{title}{BNS-GCN: Efficient Full-Graph Training of Graph Convolutional Networks with Partition-Parallelism and Random Boundary Node Sampling}.
\newblock
\showeprint[arxiv]{2203.10983}~[cs.LG]
\urldef\tempurl%
\url{https://doi.org/10.48550/arXiv.2203.10983}
\showURL{%
\tempurl}


\bibitem[Wan et~al\mbox{.}(2022b)]%
        {pipegcn}
\bibfield{author}{\bibinfo{person}{Cheng Wan}, \bibinfo{person}{Youjie Li}, \bibinfo{person}{Cameron~R. Wolfe}, \bibinfo{person}{Anastasios Kyrillidis}, \bibinfo{person}{Nam~Sung Kim}, {and} \bibinfo{person}{Yingyan Lin}.} \bibinfo{year}{2022}\natexlab{b}.
\newblock \bibinfo{title}{PipeGCN: Efficient Full-Graph Training of Graph Convolutional Networks with Pipelined Feature Communication}.
\newblock
\showeprint[arxiv]{2203.10428}~[cs.LG]
\urldef\tempurl%
\url{https://doi.org/10.48550/arXiv.2203.10428}
\showURL{%
\tempurl}


\bibitem[Ying et~al\mbox{.}(2021)]%
        {ying2021graphormer}
\bibfield{author}{\bibinfo{person}{Chengxuan Ying}, \bibinfo{person}{Tianle Cai}, \bibinfo{person}{Shengjie Luo}, \bibinfo{person}{Shuxin Zheng}, \bibinfo{person}{Guolin Ke}, \bibinfo{person}{Di He}, \bibinfo{person}{Yanming Shen}, {and} \bibinfo{person}{Tie-Yan Liu}.} \bibinfo{year}{2021}\natexlab{}.
\newblock \showarticletitle{Do transformers really perform badly for graph representation?}
\newblock \bibinfo{journal}{\emph{Advances in neural information processing systems}}  \bibinfo{volume}{34}, \bibinfo{pages}{28877--28888}.
\newblock


\bibitem[Zhang et~al\mbox{.}(2024)]%
        {zhang2024torchgt}
\bibfield{author}{\bibinfo{person}{Meng Zhang}, \bibinfo{person}{Jie Sun}, \bibinfo{person}{Qinghao Hu}, \bibinfo{person}{Peng Sun}, \bibinfo{person}{Zeke Wang}, \bibinfo{person}{Yonggang Wen}, {and} \bibinfo{person}{Tianwei Zhang}.} \bibinfo{year}{2024}\natexlab{}.
\newblock \showarticletitle{Torchgt: A holistic system for large-scale graph transformer training}. In \bibinfo{booktitle}{\emph{SC24: International Conference for High Performance Computing, Networking, Storage and Analysis}}. IEEE, \bibinfo{pages}{1--17}.
\newblock


\bibitem[Zhuang et~al\mbox{.}(2026)]%
        {zhuang2026shiro}
\bibfield{author}{\bibinfo{person}{Chen Zhuang}, \bibinfo{person}{Lingqi Zhang}, \bibinfo{person}{Benjamin Brock}, \bibinfo{person}{Du Wu}, \bibinfo{person}{Peng Chen}, \bibinfo{person}{Toshio Endo}, \bibinfo{person}{Satoshi Matsuoka}, {and} \bibinfo{person}{Mohamed Wahib}.} \bibinfo{year}{2026}\natexlab{}.
\newblock \showarticletitle{SHIRO: Near-Optimal Communication Strategies for Distributed Sparse Matrix Multiplication}. In \bibinfo{booktitle}{\emph{Proceedings of the 40th ACM International Conference on Supercomputing}}. \bibinfo{pages}{422--435}.
\newblock


\bibitem[Zhuang et~al\mbox{.}(2025)]%
        {zhuang2025supergcn}
\bibfield{author}{\bibinfo{person}{Chen Zhuang}, \bibinfo{person}{Lingqi Zhang}, \bibinfo{person}{Du Wu}, \bibinfo{person}{Peng Chen}, \bibinfo{person}{Jiajun Huang}, \bibinfo{person}{Xin Liu}, \bibinfo{person}{Rio Yokota}, \bibinfo{person}{Nikoli Dryden}, \bibinfo{person}{Toshio Endo}, \bibinfo{person}{Satoshi Matsuoka}, {et~al\mbox{.}}} \bibinfo{year}{2025}\natexlab{}.
\newblock \showarticletitle{Scaling Large-scale GNN Training to Thousands of Processors on CPU-based Supercomputers}. In \bibinfo{booktitle}{\emph{Proceedings of the 39th ACM International Conference on Supercomputing}}. \bibinfo{pages}{57--72}.
\newblock


\end{thebibliography}
